\documentclass[10pt,a4paper]{article}
\usepackage{icwm-style}
\usepackage{fontawesome5}
\usepackage{tikz}
\usetikzlibrary{arrows.meta,positioning}
\usepackage{algorithm,algpseudocode}
\definecolor{Teal}{HTML}{126B71}
\title{From Imagining Questions to Imagining Tools\\[2pt]{\fontsize{15}{18}\selectfont Building Executable World Models for Simulation Question Answering}}
\author{Ashraf Abdul-Muumin\textsuperscript{1}, Yuxin Zi\textsuperscript{2}, Kaushik Roy\textsuperscript{1}}
\affiliations{\textsuperscript{1}University of Alabama \qquad \textsuperscript{2}HPE Labs \qquad {\small\href{https://kauroy1994.github.io/imagine-tools/}{\faGlobe\,\underline{Project website}}\enspace$\cdot$\enspace\href{https://github.com/kauroy1994/imagine-tools}{\faGithub\,\underline{GitHub}}}}
\begin{document}
\raggedbottom
\twocolumn[{
\begin{paperheader}
\begin{abstract}
Simulation question answering tests whether a world model can predict a specified property of a simulated process. When an agent must build an executable world model before it sees the question, it must decide which computations to support under a limited tool budget. We study two roles for imagination in this decision. By imagining questions, the agent anticipates uses for existing tools. By imagining tools, it specifies programs for computations that the catalog lacks. Across 990 questions in four environments, selecting tools by past demand answered 97.19\% of evaluation cases with fallback available, compared with 47.37\% for selection guided by imagined questions. The latter achieved higher precision among the answers it supplied (54.73\% versus 48.60\%). To determine whether imagined questions also identified useful computations that the agent could not initially implement, we held the questions and specifications fixed and reconstructed 3,128 rejected proposals. GPT-5.3-Codex produced 1,412 programs that passed validation and Qwen3.6-27B produced 106. In the original plans, the Codex programs resolved 164 abstentions correctly and corrected 154 errors. We then tested a hybrid policy that allocates at most one position to a validated program and fills the remaining positions by past demand. Across 71,280 decisions, the Codex hybrid improved both coverage and precision when fallback was withheld. With recorded fallback predictions held fixed, it corrected 247 errors at nearly unchanged coverage. The largest gains arose on inventory transfers and smelting in Plancraft. These results show how imagined questions can guide specialized extensions to a world model whose existing tools already support recurring computational requirements.
\end{abstract}
\par
\begin{minipage}{\linewidth}\centering
\begin{tikzpicture}[x=1mm,y=.77mm,font=\small\sffamily,flow/.style={-{Stealth[length=1.9mm]},line width=.7pt,Slate},cell/.style={rounded corners=1.5pt,align=center,inner sep=0pt,minimum height=8.4mm}]
\fill[Crimson!4,rounded corners=3pt] (0,0) rectangle (109,40);
\fill[Teal!5,rounded corners=3pt] (111,0) rectangle (168,40);
\node[anchor=west,font=\sffamily\bfseries\small,text=Crimson] at (1,37){Before the question \enspace / \enspace Hybrid acquisition};
\node[anchor=west,font=\sffamily\bfseries\small,text=Teal] at (112,37){After revelation \enspace / \enspace Predict};
\node[cell,fill=white,draw=Crimson!45,minimum width=27mm] at (15,21){Scenario and\\initial tools};
\node[cell,fill=white,draw=Crimson!45,minimum width=38mm] at (52,28){Rank catalog tools\\by past demand};
\node[cell,fill=white,draw=Crimson!45,minimum width=38mm] at (52,14){Imagine questions,\\build and test tools};
\node[cell,fill=Crimson,text=white,minimum width=30mm,minimum height=17mm] at (92,21){At most one\\validated tool.\\Fill remaining\\slots by rank.};
\draw[flow] (28.5,21)--(30.5,21)|-(33,28);
\draw[flow] (28.5,21)--(30.5,21)|-(33,14);
\draw[flow] (71,28)--(74,28)|-(77,25);
\draw[flow] (71,14)--(74,14)|-(77,17);
\draw[flow] (107,18)--(115,18);
\node[cell,minimum width=23mm,fill=white,draw=Teal!60] at (126.5,18){Execute\\fixed tools};
\node[cell,minimum width=21mm,fill=Teal,text=white] at (154.5,18){Answer or\\abstain};
\draw[flow](138,18)--(144,18);
\node[font=\footnotesize\sffamily] at (126.5,29.9){Actual question};
\draw[flow](126.5,27.5)--(126.5,23.5);
\draw[flow,dashed](126.5,12.5)--(126.5,6)--(154.5,6)--(154.5,12.5);
\node[fill=Teal!5,font=\footnotesize\sffamily,inner sep=1pt] at (140.5,6){Optional fallback};
\node[anchor=west,font=\sffamily\footnotesize,text=Crimson] at (2,4.5){Commit to at most $K$ additions before revealing $q$.};
\end{tikzpicture}
\captionsetup{hypcap=false,font=footnotesize,skip=2pt}
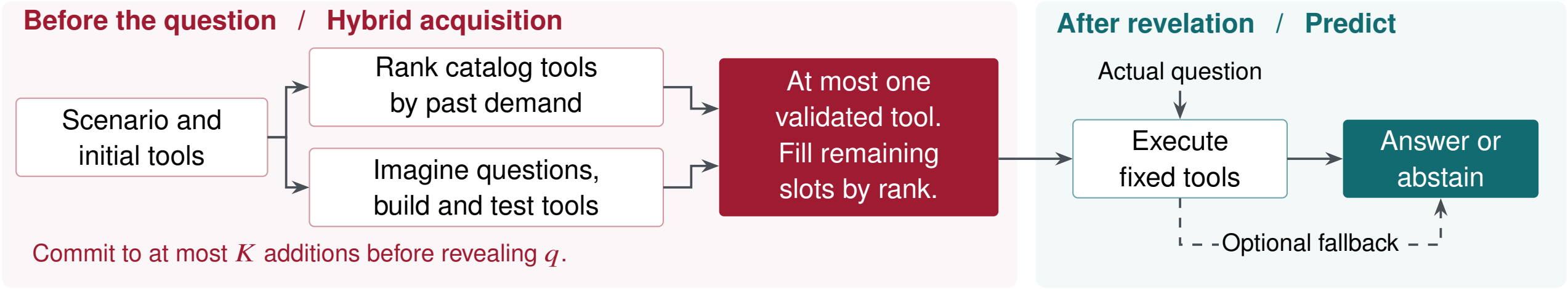
\captionof{figure}{\textbf{From imagining questions to imagining tools.} For $K>0$, the hybrid policy takes the first validated program linked to an imagined question and fills remaining positions by past demand. If none qualifies, all $K$ positions remain available for catalog tools.}\label{fig:concept}
\end{minipage}
\end{paperheader}
}]
% Local layout of floats and displayed mathematics in the two-column paper.
\begingroup
% Keep section hierarchy while removing extra breaks around run-in headings.
\titlespacing*{\section}{0pt}{6pt plus 1pt}{2pt}
\titlespacing*{\subsection}{0pt}{4pt plus 1pt}{1pt}
\titlespacing*{\paragraph}{0pt}{1pt plus .5pt}{.42em}
\setlength{\abovedisplayskip}{1.5pt plus .5pt}
\setlength{\belowdisplayskip}{1.5pt plus .5pt}
\setlength{\abovedisplayshortskip}{1pt}
\setlength{\belowdisplayshortskip}{1pt}
\setlength{\textfloatsep}{5pt plus 1pt}
\setlength{\dbltextfloatsep}{5pt plus 1pt}
\setlength{\floatsep}{4pt plus 1pt}
\setlength{\dblfloatsep}{4pt plus 1pt}
\setlength{\aboverulesep}{.32ex}\setlength{\belowrulesep}{.36ex}
\renewcommand{\arraystretch}{0.94}
\captionsetup{font=footnotesize,skip=2pt}
\tolerance=900\relax\raggedbottom
\section{Introduction}\label{sec:intro}
The predictive value of a world model depends on the properties of the environment that a downstream task requires. In simulation question answering (QA), a question specifies which property to predict, and the simulator provides a reference against which to evaluate the prediction~\citep{clev,zi2026simphysqa}. Several questions can concern the same trajectory yet require different information about its evolution. A prediction of the final state may suffice to determine an object's destination, whereas establishing whether it made contact with another object requires evidence about intermediate states. Simulation QA thus provides a setting in which we can study how the anticipated use of a world model should influence its construction. Executable world models represent aspects of an environment through programs that predict state changes, compute relations, or extract quantities from predicted states~\citep{wc,mcts,poe}. We refer to these programs as \emph{tools}. Given a question, an agent can identify a relevant computation and select or construct a tool that performs it~\citep{toolqa,pal,maker}. An agent that must prepare its model in advance faces a different problem. Each additional tool commits resources to a particular set of possible uses. Under a fixed budget, the agent must decide which predictions to support while the question that will determine their value remains unknown. Past questions provide one basis for allocating this budget. When many questions require the same operation, an agent can prepare for a large fraction of them by selecting that operation. Yet a transition that occurs infrequently across scenarios can be central to the particular scenario the agent observes. This distinction motivates \emph{imagining questions}. The agent generates plausible questions about the observation and identifies the computations that would answer them. Several questions may share a computation, so anticipating a useful operation does not require guessing the wording of the eventual question. An imagined question can also expose a gap in the model. If the catalog lacks an operation that the question requires, the agent can specify what a new program should compute and under which conditions it should return an answer. We call this process \emph{question-guided tool imagination}. Imagining tools extends the set of computations available for consideration. Realizing that extension requires an implementation that passes validation, applies to the eventual question, and improves the answer the agent would otherwise give. An agent can achieve high precision by answering a narrow range of questions, whereas another can answer a larger fraction with lower precision. This distinction matters twice in model construction. It determines how we assess the toolset as a whole and what evidence we require before admitting a specialized tool.
\par
\paragraph{Research questions.} \textbf{RQ1.} How does selecting tools by imagined questions or by past demand affect which questions the agent answers and how reliably it answers them? \textbf{RQ2.} When does a computation suggested by an imagined question yield an executable prediction, and how much depends on its implementation? \textbf{RQ3.} When does a validated program improve on the catalog tool that the agent could acquire in its place?
\begin{contributionsbox}\normalsize
\textbf{Contributions.} We formulate the construction of an executable world model under uncertainty about its future use and derive the condition under which a proposed computation justifies its acquisition cost. We distinguish the coverage of a toolset from the precision of its predictions and show how access to fallback prediction changes their relationship. Our controlled reconstruction method holds the imagined question, specification and development evidence fixed to identify useful computations among rejected proposals. Finally, we introduce a hybrid policy that reserves a position only after validation (Figure~\ref{fig:concept}). We show that imagined tools can extend coverage when the agent must otherwise abstain and correct errors when another prediction is available.
\end{contributionsbox}
\paragraph{Organization.} The rest of this paper is organized as follows. Section~\ref{sec:related} situates our work within research on executable world models and tool construction. Section~\ref{sec:method} formulates the acquisition problem and defines the hybrid policy. Sections~\ref{sec:exp} and~\ref{sec:results} present the experimental design and results. Sections~\ref{sec:discussion}--\ref{sec:conclusion} discuss the implications, limitations and conclusions.\looseness=-1{}
\section{Related Work}\label{sec:related}
\paragraph{Representing the dynamics of a simulated environment.}
Program synthesis offers a way to build world models whose predictions can be traced to individual operations. WorldCoder revises programs through interaction with the environment~\citep{wc}, and Dainese et al. search for programs that account for observed transitions~\citep{mcts}. PoE-World decomposes predictions across programmatic experts~\citep{poe}, while NeSyS uses discrepancies between neural and symbolic predictions to refine a model~\citep{nesys}. This decomposition makes selective construction possible. An agent can extend a model with a rule for a particular transition or a measurement of its consequences. Agreement with observed transitions provides evidence for the rule's accuracy. Deciding whether to allocate resources to that rule also requires an estimate of how often future questions will depend on it.\looseness=-1{}
\paragraph{Anticipating future uses of a world model.}
Imagination-augmented agents simulate possible trajectories to inform action selection~\citep{weber}. Simulation QA introduces a second source of uncertainty. Even for a fixed trajectory, the agent may need to predict an event, a state variable, or the consequence of an intervention~\citep{clev,zi2026simphysqa}. A related problem arises in streaming video QA, where an agent must retain information before it receives a query~\citep{stream}. Here the decision concerns which computations the agent will be able to execute. Imagining questions provides an explicit account of the uses that motivate each proposed computation. The evaluation question subsequently tests the value of the resulting choice.\looseness=-1{}
\paragraph{Tool construction and reuse.}
In question answering with external tools, a supplied question identifies the evidence an agent must obtain~\citep{toolqa}. ReAct uses the current objective to guide interactions~\citep{react}, and PAL translates a given problem into a program~\citep{pal}. Tool creation also supports transfer across tasks. Large Language Models as Tool Makers separates construction from repeated use~\citep{maker}, Voyager accumulates a library of executable skills~\citep{voy}, and agents can acquire experience with tools through simulated trial and error~\citep{imag}. These approaches establish how a known task or prior experience can guide construction. In our formulation the agent proposes a use for a tool from the current observation. This allows us to study whether the computation suggested by an imagined question contributes to answering a question supplied independently of the proposal.\looseness=-1{}
\paragraph{Evaluating programs with restricted applicability.}
Execution feedback can guide revision when a program produces a demonstrably incorrect output~\citep{debug}. A specialized tool may also decline to answer outside the conditions for which its rule holds. Selective prediction distinguishes the fraction of inputs receiving a prediction from the error rate on those inputs~\citep{risk}. In simulation QA this distinction applies both to an individual program and to the model that uses it. A program may answer few questions yet improve the model substantially if its answers concentrate on cases that other tools leave unresolved. When a tool makes no predictions, the same observation can arise because the validation set contains no applicable inputs or because the implementation fails to recognize them. We examine this ambiguity by holding the proposed computation and validation examples fixed across implementations. We then compare the model with and without the program at the same acquisition budget. This comparison accounts for the predictions the agent gives up when it allocates a position to a specialized computation.\looseness=-1{}
\section{Problem Formulation and Method}\label{sec:method}
\subsection{Simulation question answering under a tool budget}
We represent a simulation by an observable context $x$ and an outcome $s$. Depending on the task, $s$ may comprise a successor state, a sequence of events, or trajectories under alternative interventions. A question $q$ specifies a property $h_q$ of that outcome. The agent must estimate the reference answer $y^*=h_q(s)$ from the information available to it. We allow the distribution of questions to depend on the context. An observed action, for instance, may identify the transition of interest while leaving the candidate outcomes unknown. An executable world model consists of a set of tools and the dependencies that determine how the agent can combine them. A tool may implement a transition, derive an intermediate quantity, or extract a requested property from a predicted state. A tool of the last kind contributes to the model through its dependence on a state prediction. The agent initially has access to $T_0$, a subset of a catalog $\mathcal C$. The acquisition policy $\pi$ receives $I=(x,\mathcal C,T_0,K)$, where $K$ bounds the number of additions. The policy may use development data and internal randomness. We withhold $q$, any candidate answers, and $y^*$. The policy can rank both existing tools and proposed computations. It must complete selection and validation before question revelation. Let $A\subseteq\mathcal C\setminus T_0$ denote the selected catalog tools and $G$ the new programs that pass validation. The agent commits to the active set\looseness=-1{}
\begin{equation}\label{eq:budget}
 T=T_0\cup A\cup G,\qquad |A|+|G|\leq K.
\end{equation}
The budget in Equation~\eqref{eq:budget} limits access to operations. Policies may differ in the computation required to acquire them. After commitment, the agent receives $q$ and any candidate answers. It can execute and compose the tools in $T$ for this question. The set itself remains fixed. Let $e_T(x,q)$ denote the answer obtained by executing the available rules and readouts. We write $\bot$ when they leave the question unresolved. If the task permits a fallback predictor $f_T$, it may use the question and evidence from execution. We define $f_T(x,q)=\bot$ when the predictor is unavailable. For a valid plan, the indicator $b$ specifies whether the agent may invoke fallback ($b=1$) or must abstain on unresolved questions ($b=0$). The response is\looseness=-1{}
\begin{equation}\label{eq:answer}
\hat y_b=\begin{cases}
 e_T(x,q)&e_T(x,q)\ne\bot,\\
 f_T(x,q)&e_T(x,q)=\bot,\ b=1,\\
 \bot&\text{otherwise}.
\end{cases}
\end{equation}
We define correctness $C_b$ as the indicator that the response in Equation~\eqref{eq:answer} satisfies the scoring rule for $q$. We assign zero to an incorrect answer, an abstention, or a response that violates the required format.
\paragraph{Coverage and precision of the world model.}
Let $R_b$ indicate that the agent supplies an answer in the required format. Correctness implies $R_b=1$. For a fixed policy and a common population of questions, define coverage $\kappa_b=\Pr(R_b=1)$ and precision $p_b=\Pr(C_b=1\mid R_b=1)$ when $\kappa_b>0$. Conditioning on whether the agent answers gives
\begin{equation}\label{eq:reliability}
 \Pr(C_b=1)=\kappa_b\,p_b.
\end{equation}
Equation~\eqref{eq:reliability} distinguishes two ways to improve simulation QA. An additional tool can supply a prediction where the model would abstain, or it can replace an incorrect prediction. The first changes the population of answered questions. Consequently, two policies can differ in precision even when they give identical answers on every question they both resolve. We use paired changes in individual responses to distinguish these mechanisms.\looseness=-1{}
\subsection{Imagining questions and imagining tools}
The objective of acquisition is to maximize the probability of a correct response before the agent knows which property it will need to predict. For a feasible set $T$, let $a_b(T,q,I)$ denote the conditional probability of success if the agent uses $T$ to answer $q$ given $I$. For a discrete question space the expected accuracy is\looseness=-1{}
\begin{equation}\label{eq:demand}
 V_b(T\mid I)=\textstyle\sum_q \Pr(q\mid I)\,a_b(T,q,I).
\end{equation}
Equation~\eqref{eq:demand} separates uncertainty about the use of the model from uncertainty about the resulting prediction. A frequently requested property can have little influence on the optimal acquisition decision if the initial tools already support it. The agent must therefore relate anticipated questions to the capabilities of the model it can construct.\looseness=-1{}
\paragraph{Question imagination.} Given $I$, the agent generates a finite set $\widetilde Q$ of plausible questions. For each $\tilde q\in\widetilde Q$ it identifies operations that would contribute to an answer. The resulting association allows a single operation to serve several questions and a question to depend on several operations. The agent uses these associations to rank eligible tools. This formulation requires neither a calibrated sample from $\Pr(q\mid I)$ nor an explicit estimate of the probabilities in Equation~\eqref{eq:demand}.\looseness=-1{}
\paragraph{Question-guided tool imagination.} When the agent anticipates a computation beyond the catalog, it links the imagined question $\tilde q$ to a specification $u$ of the operation it needs. The planner ranks these specifications alongside existing tools. The original policy reserves a position for each shortlisted specification. The hybrid policy makes the final allocation after validation. For each selected specification, a constructor uses $(I,\tilde q,u)$ and development evidence to produce a candidate program $g$. The agent can generate the question and specification jointly. Their association records the proposed use of the program and makes it possible to vary the implementation while preserving that use.
\begin{figure}[t]
\begin{contributionsbox}
\refstepcounter{algorithm}\label{alg:imag}%
\noindent\textbf{\textcolor{Crimson}{Algorithm~\thealgorithm.} Acquisition with imagined tools}\par
\renewcommand{\algorithmicindent}{1.15em}
\algrenewcommand\alglinenumber[1]{\footnotesize\textcolor{Crimson}{#1:}}
\footnotesize
\algtext*{EndIf}\algtext*{EndFor}
\begin{algorithmic}[1]
\setlength{\itemsep}{0pt}\setlength{\parsep}{0pt}
\Require $I$, development data, attempt limit $J$, support $m$, fallback rule $b$, allocation policy
\State Imagine $\widetilde Q$ and rank its linked tools and specifications
\State $A\gets\varnothing$, $G\gets\varnothing$
\For{each entry in the ranking, up to $K$ entries}
 \If{entry is a catalog operation $a$}
  \State $A\gets A\cup\{a\}$
 \Else
  \State Get $(\tilde q,u)$ and set $\mathcal H\gets\varnothing$
  \State Select probe $P$ and use fixed validation set $\mathcal V$
  \For{$j=1,\ldots,J$}
   \State Construct $g$ from $I,\tilde q,u,\mathcal H$ and examples
   \State Probe $g$ on $P$ and, if $L_P(g)$, check $\mathcal V$
   \If{Equation~\eqref{eq:admit} holds}
    \State $G\gets G\cup\{g\}$ and exit the retry loop
   \EndIf
   \State Append the development feedback to $\mathcal H$
  \EndFor
 \EndIf
\EndFor
\If{the allocation policy is hybrid}
  \State If $G\ne\varnothing$, retain only its first program by rank
  \State $A\gets F_{K-|G|}$ by development frequency
\EndIf
\State Fix $T$ by Equation~\eqref{eq:budget}, then reveal $q$
\State \Return the response in Equation~\eqref{eq:answer}
\end{algorithmic}
\end{contributionsbox}
\end{figure}
\subsection{Validation of specialized tools}
The distinction in Equation~\eqref{eq:reliability} also governs which programs an agent should admit. A specialized tool should return an answer when its rule applies and abstain otherwise. We evaluate these behaviors on a nonempty set $D$ of labeled development examples. Let $N_D(g)$ count answers and $W_D(g)$ count incorrect answers. For a program that executes successfully, we define coverage and conditional error as\looseness=-1{}
\begin{equation}\label{eq:coverage}
 \kappa_D(g)=\tfrac{N_D(g)}{|D|},\qquad
 \rho_D(g)=\tfrac{W_D(g)}{N_D(g)}\quad (N_D(g)>0).
\end{equation}
At zero coverage the error rate in Equation~\eqref{eq:coverage} is undefined. An admission criterion based solely on the number of mistakes would therefore treat a program that always abstains as favorably as a program that answers every input correctly. We require evidence of both accuracy and use. A probe set $P$ supplies diagnostic examples for revision. A separate validation set $\mathcal V$ measures support for the candidate. Let $L_D(g)$ indicate successful loading and execution with no incorrect answers on $D$. For a minimum of $m>0$ validation answers, we admit $g$ if and only if\looseness=-1{}
\begin{equation}\label{eq:admit}
 L_P(g)\land L_{\mathcal V}(g)\land [N_{\mathcal V}(g)\ge m].
\end{equation}
Algorithm~\ref{alg:imag} applies Equation~\eqref{eq:admit} to successive implementations of the same specification. After an unsuccessful attempt, the constructor conditions its revision on the accumulated feedback $\mathcal H$. Admission ends revision. In the original policy, if all $J$ attempts fail, the corresponding position remains vacant. Validation establishes how often the program answered correctly on the supplied examples. Its contribution to the evaluation question depends on the conditions under which it returns an answer.\looseness=-1{}
\subsection{Value of selection and construction}
\paragraph{Selection from a fixed catalog.}
We first characterize the potential benefit of anticipating questions from the scenario. Fix the catalog, initial tools, and budget, and let $\mathcal F$ contain all feasible catalog toolsets. Let $T^*$ maximize expected accuracy among choices independent of $x$. The largest improvement obtainable by conditioning selection on the scenario is\looseness=-1{}
\begin{equation}\label{eq:gain}
 B_b=\mathbb E_I\!\left[\max_{T\in\mathcal F}V_b(T\mid I)-V_b(T^*\mid I)\right].
\end{equation}
For each $I$, the maximum in Equation~\eqref{eq:gain} is at least the value of $T^*$. Consequently, $B_b>0$ precisely when some alternative strictly improves on $T^*$ on a set of scenarios of positive probability (Appendix~\ref{app:value}). This condition explains why better anticipation of the question need not improve selection. For example, questions about the first and last collisions on a trajectory may both require the same contact detector. A shift in their relative probabilities leaves the preferred tool unchanged if the detector supplies both answers. If the competing questions instead require a contact detector and a position estimate, the same shift can reverse the optimal choice for the final available position.\looseness=-1{}
\paragraph{Construction under uncertain admission.}
Consider a single remaining position and fix the other tools $S$ and information $I$. Write $v_0$ for expected accuracy with $S$ and $v_a$ for expected accuracy after adding catalog tool $a$. A proposed specification $u$ yields an admitted tool with probability $p$. Let $v_+$ be expected accuracy conditional on admission. Assume the construction procedure draws no additional information about the evaluation outcome and rejection leaves the executor with $S$. The proposed tool has greater expected value than $a$ exactly when\looseness=-1{}
\begin{equation}\label{eq:criterion}
 p(v_+-v_0)>v_a-v_0.
\end{equation}
Conditioning on admission gives $pv_++(1-p)v_0$ for the expected accuracy of the proposal (Appendix~\ref{app:value}). Equation~\eqref{eq:criterion} charges the proposal for the catalog choice it displaces even when construction fails. This feature of Algorithm~\ref{alg:imag} suggests a second allocation rule that defers displacement until the agent has evidence that it can implement the proposed computation.\looseness=-1{}
\subsection{Hybrid acquisition under a fixed budget}\label{sec:hybrid}
Let $F_j$ contain the first $j$ eligible catalog tools ranked by development frequency, or all eligible tools if fewer remain. Write $T_F=T_0\cup F_K$. The hybrid policy uses the same ranked proposals and development checks as the original policy. Let $H$ indicate that $K>0$ and at least one program qualifies. For $H=1$, let $g$ be the first admitted program in the proposal ranking. Algorithm~\ref{alg:imag} assigns\looseness=-1{}
\begin{equation}\label{eq:hybrid}
 T_H=\begin{cases}
 T_0\cup F_{K-1}\cup\{g\} & H=1,\\
 T_F & H=0.
 \end{cases}
\end{equation}
The policy in Equation~\eqref{eq:hybrid} uses no information about whether $g$ will answer the eventual question. When $H=1$, define $S=T_0\cup F_{K-1}$ and abbreviate $V_b(T\mid I)$ by $V(T)$. The change in expected accuracy for a given admitted program is
\begin{equation}\label{eq:exchange}
\begin{aligned}
 V(T_H)-V(T_F)={}&[V(S\cup\{g\})-V(S)]\\
 &-[V(T_F)-V(S)].
\end{aligned}
\end{equation}
Equation~\eqref{eq:exchange} separates the contribution of the program from the value of the last catalog choice. The second term vanishes when the catalog leaves spare capacity. If no program qualifies, the two policies coincide. This distinction permits a direct test of whether a useful program justifies replacing an available operation.\looseness=-1{}
\subsection{Attribution of changes in predictive accuracy}
Let $\pi_T$ denote the original policy that imagines questions and tools, and $\pi_Q$ the policy that only imagines questions. The two can select different catalog tools. For matched decision $i$, let $d_i=C_{b,i}(\pi_T)-C_{b,i}(\pi_Q)$ and set $U_i=1$ if a generated program supplies the final answer under $\pi_T$ and zero otherwise. The accuracy difference over $n$ decisions satisfies\looseness=-1{}
\begin{equation}\label{eq:bound}\begin{gathered}
 \Delta = \underbrace{\tfrac1n\textstyle\sum_i U_i d_i}_{\Delta_{\rm use}}
 +\underbrace{\tfrac1n\textstyle\sum_i(1-U_i)d_i}_{\Delta_{\rm other}},\\[-1pt]
 |\Delta_{\rm use}|\leq \tfrac1n\textstyle\sum_i U_i .
\end{gathered}\end{equation}
Since $|d_i|\leq1$, Equation~\eqref{eq:bound} limits the contribution of decisions with direct use to their share of all decisions. The remaining term includes changes in catalog selection and response validity as well as any influence of generated evidence on another predictor. Separating the two terms identifies how much of a policy difference could arise on decisions where a new program actually supplied the answer.\looseness=-1{}
\paragraph{Controlled reconstruction.}
We exploit the vacant position left by a rejected program to evaluate its specification independently of a new acquisition decision. We ask another constructor to implement the same specification using the same imagined question and development evidence. We call the proposal \emph{recovered} if its new implementation satisfies Equation~\eqref{eq:admit}. We insert recovered tools in their reserved positions and preserve all other choices. Both versions of the plan satisfy Equation~\eqref{eq:budget}. We distinguish \emph{applicability}, a response of the required type on the evaluation input, from \emph{direct use}, selection of that response as the final answer. An applicable program can yield to an earlier operation. In replay we define $d_i$ as the change in correctness relative to the original plan and $U_i$ as direct use of a recovered program. We preserve the original response whenever $U_i=0$. Equation~\eqref{eq:bound} then gives $\Delta=\Delta_{\rm use}$, which measures the additional correct answers attributable to the recovered programs under fixed execution priorities.\looseness=-1{}
\begingroup
\titleformat{\subsection}[runin]{\normalsize\bfseries\color{Ink}}{\thesubsection}{.42em}{}[.]
\titlespacing*{\subsection}{0pt}{4pt}{.42em}
\section{Experimental Design}\label{sec:exp}
We first compare the four original policies to assess how imagining questions affects catalog selection (\textbf{RQ1}). We then hold the proposed computations fixed and vary their implementation (\textbf{RQ2}). Finally, we evaluate whether validated programs improve the toolset selected by development frequency (\textbf{RQ3}). The original plan leaves a vacancy when construction fails. The hybrid comparison asks whether the same program improves on a tool that the agent could acquire instead.\looseness=-1{}
\begin{table*}[t]
\caption{\textbf{Observations and computational requirements across 990 questions from 574 source groups.} The Sets column counts distinct combinations of required operations, excluding fallback and development lookup. Modal gives the share (\%) requiring the most common combination.}\label{tab:env}
\centering\small\setlength{\tabcolsep}{3pt}
\begin{tabularx}{\linewidth}{@{}lrrrr>{\raggedright\arraybackslash}X>{\raggedright\arraybackslash}p{.269\linewidth}@{}}\toprule
Environment & Questions & Groups & Sets & Modal & Observation before acquisition & Target and scoring after revelation\\\midrule
Plancraft~\citep{plan} &496&324&3&65.32& Inventory and action that moves or smelts an item & Exact index of the next inventory among the candidates\\
ScienceWorld~\citep{sci}&194&100&8&34.02& Task, action and up to 3,500 trailing characters of history & Exact index of the next observation among the candidates\\
CLEVRER~\citep{clev}&200&100&3&56.50& Object attributes, segment length and first and last two observed frames & Reference choice set or normalized text for a property or event\\
SimPhysQA~\citep{zi2026simphysqa}&100&50&6&33.00& Initial and final measurements over $0.2$~s, controller and scheduled events & Value by time and branch, exact for Booleans and within tolerance otherwise\\\bottomrule
\end{tabularx}
\end{table*}
\subsection{Information available before acquisition}
We selected four environments that vary in how precisely the observation identifies the required prediction (Table~\ref{tab:env}). In NeSyS records~\citep{nesys} from Plancraft and ScienceWorld, the action identifies the transition of interest. The agent must prepare rules that distinguish alternative successor states before it sees the candidates. In the other two environments several properties of the same motion remain plausible targets. The agent must anticipate both the property and the computation it requires. In CLEVRER the executor can inspect the observed first quarter of the sequence. Later motion and future collision labels remain hidden. In SimPhysQA the observation describes a robotic arm or a tethered load. Appendix~\ref{app:data} specifies the partitions and scoring rules.\looseness=-1{}
\subsection{Comparing acquisition policies}
To assess which computations recur, we map each question to the operations needed to answer it and measure how often the active toolset contains the complete set. We use the revealed question only for retrospective scoring. In an exploratory analysis we distinguish questions that require at least one operation present in fewer than 20\% of development cases from those whose operations all meet this threshold (Appendix~\ref{app:diagnostics}). We assign approximately half the catalog to each source group before acquisition. We hold the initial tools, observation, model, budget, and instruction condition fixed across the four policies. Each comparison changes the information or decisions available to the planner.\looseness=-1{}
\paragraph{Selection without explicit questions.} \textsc{Frequency} ranks eligible tools by how often deterministic rules identify them as necessary for development questions. It uses development statistics that the other planners do not receive explicitly. \textsc{Direct} asks a language model to rank eligible tools using the current observation and catalog descriptions. The former captures recurring demand within an environment. The latter allows the ranking to depend on the scenario without requiring the planner to identify a specific use for each tool.\looseness=-1{}
\paragraph{Selection and construction through imagination.} \textsc{ImagineQ} asks the model to generate one to three plausible questions and link each requested tool to at least one of them. \textsc{ImagineTool} additionally permits one new tool specification per imagined question. The planner supplies questions, specifications, and a joint ranking in a single response. In a separate call, the same model receives the specification and its associated question verbatim. We verified this association for all 3,158 proposed tools. Appendix~\ref{app:prompt} reports the instructions and the constraints on the returned plan.\looseness=-1{}
\paragraph{Interpretation of the contrasts.}
Comparing \textsc{ImagineQ} with \textsc{Direct} measures the effect of requesting explicit questions together with the required links. Comparing either with \textsc{Frequency} tests whether the resulting selection improves on past demand. The frequency ranking approximates demand for individual operations. It may depart from the optimal fixed set in Equation~\eqref{eq:gain} when tools depend on one another. Finally, \textsc{ImagineTool} and \textsc{ImagineQ} can differ in the ranking, the validity of a plan, and the operations available to the executor. We use Equation~\eqref{eq:bound} to distinguish the overall policy contrast from the contribution of direct use.\looseness=-1{}
\paragraph{Execution priority.}
In Plancraft and ScienceWorld the executor first checks the candidate outcomes against available catalog rules. A generated program may answer if the rules leave the outcome unresolved. In CLEVRER a program can execute after a scene rule has supplied an answer. In SimPhysQA the executor checks whether the acquired operations suffice to predict the requested physical quantity before consulting a generated program. We record the operation that determines the final answer under each environment's execution order (Appendix~\ref{app:data}).\looseness=-1{}
\subsection{Implementation and validation of imagined tools}
We reserve 30\% of development groups for validation. Each constructor receives the proposed computation, linked question, observation, domain interface, and up to six labeled examples from the remaining groups. The constructor produces a deterministic Python function that returns an answer with supporting evidence or abstains. We evaluate each implementation on up to 300 probe examples. A program that passes the probe must answer at least three validation examples with no execution errors or incorrect predictions. We allow three attempts per proposal. The constructor receives concrete examples of probe failures when available and only aggregate counts from validation. These counts inform revision, so validation participates in program selection. Evaluation questions supply no feedback. Each case starts with its assigned catalog tools and inherits no generated programs from earlier cases.\looseness=-1{}
\paragraph{Diagnosis of rejected programs.}
We classify each attempt by the requirements in Equation~\eqref{eq:admit}. A loading or execution failure takes precedence over a wrong answer. Among programs that execute successfully, we separate incorrect predictions from insufficient validation support in the absence of errors. For the latter group, we also check whether the program answered any probe examples. This comparison establishes whether the absence of answers extends across both partitions. Appendix~\ref{app:counts} describes the selection of probes, the treatment of mixed failures, and the feedback after each attempt.\looseness=-1{}
\subsection{Matched reconstruction and downstream replay}
We use GPT-4.1, GPT-4.1 mini, and Llama 3.3 70B Instruct as planners and initial constructors. The original comparison varies both the computations each model proposes and its ability to implement them. To isolate the contribution of implementation, we reconstruct all 3,128 rejected proposals using Qwen3.6-27B and GPT-5.3-Codex, denoted Qwen and Codex. Both receive identical initial requests, up to three attempts, and an allowance of 8,192 output tokens per attempt. Each revises its own program in response to its own feedback. We preserve the original admission test. The original constructors received 2,400 tokens per attempt, so the matched comparison concerns Qwen and Codex. We group identical requests before generation and map each result back to its original positions. We also reconstruct the 30 previously admitted proposals as positive controls (Appendix~\ref{app:replay}). For each constructor we first test every recovered program independently on the corresponding evaluation input. We then restore the recorded execution order, keeping the original catalog choices and previously admitted programs. A recovered program can supply the answer only in its reserved position. When none supplies the answer, we retain the recorded response, including any fallback prediction. This procedure isolates changes in the final answer under fixed downstream predictions. Appendix~\ref{app:impact} quantifies sensitivity to the possibility that new evidence would have changed a hosted prediction.\looseness=-1{}
\subsection{Evaluating the hybrid policy}
We replay Equation~\eqref{eq:hybrid} separately with the original admissions and with the additional programs recovered by each constructor. We retain the proposals the agent made before question revelation. The agent never observes evaluation performance when allocating a position. We recompute the catalog response for the resulting toolset. Under strict execution we withhold fallback predictions. When fallback is allowed, we hold the hosted response fixed wherever the altered toolset still requires it and bound the effect of changing that response. We compare the hybrid with an empty position and a uniformly sampled eligible catalog tool on the same decisions (Appendix~\ref{app:hybrid}).\looseness=-1{}
\subsection{Evaluation units and statistical analysis}
We vary two instructions independently. Acquisition guidance asks the planner to identify missing operations from the observed state and actions. Answering guidance asks the hosted predictor to check proposed answers against the available evidence and abstain when it cannot resolve the question. We test neither instruction, each alone, and both together. To estimate the effect of either instruction we average over both levels of the other. The budgets are $K\in\{0,1,2,3,4,6,10\}$. For the policy comparison we average over the six positive budgets and four instruction conditions, yielding 24 evaluations per question, model, and policy. We report $K=0$ separately as a control in which acquisition cannot change the toolset. We match the number of permitted additions across policies while allowing model calls to vary in number and length. We score each execution under both conditions in Equation~\eqref{eq:answer}. For the original policies we use the recorded response when fallback is available. To measure how many answers the executable rules support, we also replace responses from hosted inference, nearest-transition retrieval, or direct physical prediction with abstentions. Both scores use the same plan. We measure admission per proposed tool and accuracy per evaluation decision. A decision pairs one question with a planner, instruction condition and budget. A single decision can include several proposals. For reconstruction under the original plan, we report the effect across all 83,160 decisions and among the 2,926 with at least one rejection. The first measures the realized improvement at the observed proposal frequency. The second measures the improvement where a recovered tool can affect the answer. For hybrid acquisition, we compare all 71,280 positive-budget decisions with \textsc{Frequency}, including decisions without a qualifying program. For $n$ decisions we count correct answers $c$, wrong answers $w$, abstentions $a$ and invalid responses $j$ separately. Coverage is $(c+w)/n$ and precision is $c/(c+w)$ for at least one answer. Each decision requires one answer, so recall equals accuracy $c/n$. We report the harmonic mean of precision and recall, $F_1=2c/(n+c+w)$ alongside the two sources of nonresponse, $a/n$ and $j/n$. We compute pointwise 95\% intervals from 10,000 paired bootstrap samples of source groups within environments. Each sample preserves all observations from a given source (Appendices~\ref{app:grid} and~\ref{app:impact}).\looseness=-1{}
\paragraph{Sensitivity analyses.}
We repeat the policy comparison on evaluations with four valid response formats. Because this restriction can change the mix of questions, we also decompose each unrestricted contrast according to whether either response violated the required format (Appendix~\ref{app:format}). To assess the influence of repeated programs, we count identical final source strings once within each model and environment. For reconstruction we separately report recovery per distinct initial request. These analyses distinguish repeated use of a specification from repeated generation of the same implementation.\looseness=-1{}
\endgroup
\section{Results}\label{sec:results}
\begin{table*}[t]
\caption{\textbf{Answer quality (\%) on 71,280 decisions per policy.} Coverage, abstention (Abst.) and invalid format (Inv.) rates sum to 100\% up to rounding. Strict execution withholds fallback. Hybrids preserve original admissions and use frozen fallback on the right.}\label{tab:quality}
\centering\small\setlength{\tabcolsep}{2pt}
\begin{tabular*}{\linewidth}{@{\extracolsep{\fill}}l*{12}{r}@{}}\toprule
&\multicolumn{6}{c}{Strict execution}&\multicolumn{6}{c}{Fallback available}\\\cmidrule(lr){2-7}\cmidrule(l){8-13}
Policy &Precision&Recall&Coverage&$F_1$&Abst.&Inv.&Precision&Recall&Coverage&$F_1$&Abst.&Inv.\\\midrule
Frequency &79.20&15.25&19.26&25.58&80.73&0.01&48.60&47.23&97.19&47.90&2.80&0.01\\
Direct &81.55&13.31&16.32&22.89&72.32&11.36&52.95&32.75&61.85&40.47&26.79&11.36\\
ImagineQ &83.43&10.91&13.08&19.30&59.34&27.58&54.73&25.92&47.37&35.18&25.05&27.58\\
ImagineTool &88.28&11.08&12.55&19.68&65.21&22.24&54.28&27.35&50.38&36.37&27.38&22.24\\\midrule
Hybrid, original &79.20&15.26&19.26&25.59&80.72&0.01&48.60&47.23&97.19&47.90&2.80&0.01\\
Hybrid, Qwen &79.28&15.33&19.34&25.69&80.65&0.01&48.64&47.27&97.19&47.95&2.80&0.01\\
Hybrid, Codex &79.76&15.81&19.82&26.39&80.16&0.01&48.97&47.60&97.20&48.27&2.78&0.01\\\bottomrule
\end{tabular*}
\end{table*}
\begin{figure*}[t]\centering
\begin{tikzpicture}[x=1mm,y=.78mm,font=\footnotesize\sffamily]
\begin{scope}[xshift=0mm]
\node[anchor=west,font=\small\sffamily\bfseries] at (0,34){\textcolor{Crimson}{A}\quad Coverage (\%)};
\draw[Slate!22] (9,0.00)--(63,0.00);\node[left] at (9,0.00){40};
\draw[Slate!22] (9,7.00)--(63,7.00);\node[left] at (9,7.00){55};
\draw[Slate!22] (9,14.00)--(63,14.00);\node[left] at (9,14.00){70};
\draw[Slate!22] (9,21.00)--(63,21.00);\node[left] at (9,21.00){85};
\draw[Slate!22] (9,28.00)--(63,28.00);\node[left] at (9,28.00){100};
\node[below] at (9,0){1};\node[below] at (15,0){2};\node[below] at (21,0){3};\node[below] at (27,0){4};\node[below] at (39,0){6};\node[below] at (63,0){10};\node at (36,-6.6){Acquisition budget $K$};
\draw[Crimson,line width=.85pt,solid] (9,24.34)--(15,27.11)--(21,27.24)--(27,27.24)--(39,27.09)--(63,27.09);\fill[Crimson] (9,24.34) circle (.44mm);\fill[Crimson] (15,27.11) circle (.44mm);\fill[Crimson] (21,27.24) circle (.44mm);\fill[Crimson] (27,27.24) circle (.44mm);\fill[Crimson] (39,27.09) circle (.44mm);\fill[Crimson] (63,27.09) circle (.44mm);\node[anchor=west,text=Crimson,font=\scriptsize\sffamily\bfseries] at (63.6,27.09){Frequency};
\draw[Teal,line width=.85pt,densely dashed] (9,6.22)--(15,7.58)--(21,8.15)--(27,8.50)--(39,17.85)--(63,12.87);\fill[Teal] (9,6.22) circle (.44mm);\fill[Teal] (15,7.58) circle (.44mm);\fill[Teal] (21,8.15) circle (.44mm);\fill[Teal] (27,8.50) circle (.44mm);\fill[Teal] (39,17.85) circle (.44mm);\fill[Teal] (63,12.87) circle (.44mm);\node[anchor=west,text=Teal,font=\scriptsize\sffamily\bfseries] at (63.6,12.87){Direct};
\draw[Slate,line width=.85pt,dash dot] (9,2.30)--(15,3.44)--(21,3.81)--(27,4.22)--(39,3.86)--(63,3.00);\fill[Slate] (9,2.30) circle (.44mm);\fill[Slate] (15,3.44) circle (.44mm);\fill[Slate] (21,3.81) circle (.44mm);\fill[Slate] (27,4.22) circle (.44mm);\fill[Slate] (39,3.86) circle (.44mm);\fill[Slate] (63,3.00) circle (.44mm);\node[anchor=west,text=Slate,font=\scriptsize\sffamily\bfseries] at (63.6,1.80){ImagineQ};
\draw[black,line width=.85pt,densely dotted] (9,3.36)--(15,4.50)--(21,5.04)--(27,5.19)--(39,5.25)--(63,5.72);\fill[black] (9,3.36) circle (.44mm);\fill[black] (15,4.50) circle (.44mm);\fill[black] (21,5.04) circle (.44mm);\fill[black] (27,5.19) circle (.44mm);\fill[black] (39,5.25) circle (.44mm);\fill[black] (63,5.72) circle (.44mm);\node[anchor=west,text=black,font=\scriptsize\sffamily\bfseries] at (63.6,6.80){ImagineTool};
\end{scope}
\begin{scope}[xshift=84mm]
\node[anchor=west,font=\small\sffamily\bfseries] at (0,34){\textcolor{Crimson}{B}\quad Precision among answers (\%)};
\draw[Slate!22] (9,0.00)--(63,0.00);\node[left] at (9,0.00){46};
\draw[Slate!22] (9,5.60)--(63,5.60);\node[left] at (9,5.60){48};
\draw[Slate!22] (9,11.20)--(63,11.20);\node[left] at (9,11.20){50};
\draw[Slate!22] (9,16.80)--(63,16.80);\node[left] at (9,16.80){52};
\draw[Slate!22] (9,22.40)--(63,22.40);\node[left] at (9,22.40){54};
\draw[Slate!22] (9,28.00)--(63,28.00);\node[left] at (9,28.00){56};
\node[below] at (9,0){1};\node[below] at (15,0){2};\node[below] at (21,0){3};\node[below] at (27,0){4};\node[below] at (39,0){6};\node[below] at (63,0){10};\node at (36,-6.6){Acquisition budget $K$};
\draw[Crimson,line width=.85pt,solid] (9,3.08)--(15,4.06)--(21,7.81)--(27,6.83)--(39,9.58)--(63,11.98);\fill[Crimson] (9,3.08) circle (.44mm);\fill[Crimson] (15,4.06) circle (.44mm);\fill[Crimson] (21,7.81) circle (.44mm);\fill[Crimson] (27,6.83) circle (.44mm);\fill[Crimson] (39,9.58) circle (.44mm);\fill[Crimson] (63,11.98) circle (.44mm);\node[anchor=west,text=Crimson,font=\scriptsize\sffamily\bfseries] at (63.6,11.98){Frequency};
\draw[Teal,line width=.85pt,densely dashed] (9,20.22)--(15,21.03)--(21,23.21)--(27,24.19)--(39,12.96)--(63,17.84);\fill[Teal] (9,20.22) circle (.44mm);\fill[Teal] (15,21.03) circle (.44mm);\fill[Teal] (21,23.21) circle (.44mm);\fill[Teal] (27,24.19) circle (.44mm);\fill[Teal] (39,12.96) circle (.44mm);\fill[Teal] (63,17.84) circle (.44mm);\node[anchor=west,text=Teal,font=\scriptsize\sffamily\bfseries] at (63.6,17.84){Direct};
\draw[Slate,line width=.85pt,dash dot] (9,23.10)--(15,24.11)--(21,26.46)--(27,26.21)--(39,21.39)--(63,25.26);\fill[Slate] (9,23.10) circle (.44mm);\fill[Slate] (15,24.11) circle (.44mm);\fill[Slate] (21,26.46) circle (.44mm);\fill[Slate] (27,26.21) circle (.44mm);\fill[Slate] (39,21.39) circle (.44mm);\fill[Slate] (63,25.26) circle (.44mm);\node[anchor=west,text=Slate,font=\scriptsize\sffamily\bfseries] at (63.6,27.65){ImagineQ};
\draw[black,line width=.85pt,densely dotted] (9,20.55)--(15,21.48)--(21,25.42)--(27,24.25)--(39,23.63)--(63,23.52);\fill[black] (9,20.55) circle (.44mm);\fill[black] (15,21.48) circle (.44mm);\fill[black] (21,25.42) circle (.44mm);\fill[black] (27,24.25) circle (.44mm);\fill[black] (39,23.63) circle (.44mm);\fill[black] (63,23.52) circle (.44mm);\node[anchor=west,text=black,font=\scriptsize\sffamily\bfseries] at (63.6,22.22){ImagineTool};
\end{scope}
\end{tikzpicture}
\caption{\textbf{Tool budget and answer quality with fallback available.} Each point represents 11,880 decisions. Policies rank tools anew at each budget. Coverage uses all decisions, whereas precision uses each policy's answered subset. The vertical scales differ.}\label{fig:precision}
\end{figure*}
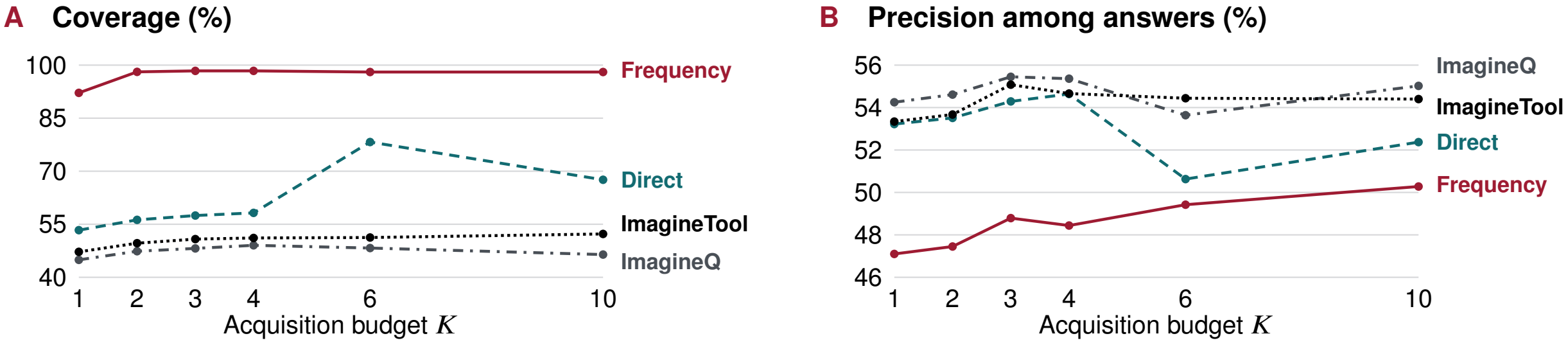
\subsection{RQ1. Coverage and precision of selected tools}
All four policies face the same questions. The tools they acquire determine which questions receive an answer. With fallback available, \textsc{Frequency} achieved the highest recall in all twelve planner--environment comparisons (Table~\ref{tab:policy}). The ordering changes when we ask how often a supplied answer is correct. Among the answers supplied by \textsc{ImagineQ}, 54.73\% were correct, the highest pooled precision. For \textsc{Frequency}, precision was 48.60\% (Table~\ref{tab:quality}). Yet \textsc{ImagineQ} supplied answers on 47.37\% of decisions, compared with 97.19\% for \textsc{Frequency}. By Equation~\eqref{eq:reliability}, this difference in coverage more than offsets its higher precision. The resulting $F_1$ scores were 35.18\% and 47.90\%, respectively. Under strict execution, \textsc{ImagineTool} achieved 88.28\% precision at 12.55\% coverage. These comparisons describe the reliability of the answers each policy supplies. The policies may answer different questions.\looseness=-1{}
\paragraph{Why questions go unanswered.}
An explicit abstention means that the agent supplied no prediction. An invalid response also reduces coverage, even when the agent attempted to answer. Under strict execution, \textsc{ImagineQ} abstained less often than \textsc{Frequency} (59.34\% versus 80.73\%), yet answered fewer questions because 27.58\% of its responses violated the format. To assess how these requirements affect the comparison with \textsc{Direct}, we partitioned the paired differences by response validity. For Llama, pairs with two valid formats accounted for only 27 of the 3,500 fewer correct answers under \textsc{ImagineQ} with fallback available. For GPT-4.1 they accounted for 286 of 294. \textsc{Frequency} retained its lead when we restricted the comparison to decisions with valid formats under all four policies (Table~\ref{tab:grid}).\looseness=-1{}
\paragraph{Recurring requirements and access to predictions.}
A ranking based on past demand can serve several questions through the same computation. In Plancraft, 324 of 496 questions concern crafting grids. \textsc{Frequency} acquired every required operation on 83.80\% of grid decisions, compared with 52.97\% for \textsc{Direct}. For inventory transfers and smelting, the corresponding rates were 71.71\% and 72.74\%. The observed action can identify these less frequent transitions even before the agent receives candidate outcomes. We return to this distinction in RQ3.\looseness=-1{}
\paragraph{How the environment changes the value of a tool.}
In SimPhysQA, \textsc{Frequency} acquired the complete set of required operations on 89.33\% of decisions and answered 51.50\% correctly under strict execution. In CLEVRER the corresponding figures were 71.67\% and zero. The available operations describe the observed motion, but no catalog rule resolved an evaluation question. Access to fallback therefore determined whether these policies could supply an answer. In ScienceWorld, \textsc{Direct} achieved higher strict recall than \textsc{Frequency} (6.39\% versus 5.76\%), while \textsc{Frequency} provided more frequent access to fallback (95.79\% versus 58.53\%). Thus a policy's advantage with fallback can arise from access to the predictor as well as from the operations that compute an answer directly (Appendix~\ref{app:diagnostics}).\looseness=-1{}
\paragraph{Additional capacity and guidance.}
Figure~\ref{fig:precision} shows that increasing the budget from one to ten tools raised coverage from 92.15\% to 98.06\% for \textsc{Frequency} and from 44.93\% to 46.43\% for \textsc{ImagineQ}. Explicit acquisition guidance changed recall with fallback by $-1.26$ percentage points for \textsc{Direct}, $-0.83$ for \textsc{ImagineQ} and $+0.05$ for \textsc{ImagineTool} (95\% interval $-0.40$ to $+0.51$ for the latter). The aggregate comparison leaves open whether guidance helped the agent specify computations that its initial implementation could not deliver.\looseness=-1{}
\begin{table*}[t]
\caption{\textbf{Reconstructing rejected proposals.} We count validation passes, valid evaluation responses, selected responses and correct selections. Gain measures additional correct decisions over the original \textsc{ImagineTool} plan with fallback available.}\label{tab:replay}
\centering\small\setlength{\tabcolsep}{2pt}\renewcommand{\arraystretch}{0.88}
\begin{tabular*}{\linewidth}{@{\extracolsep{\fill}}lr*{10}{r}@{}}\toprule
& &\multicolumn{5}{c}{Qwen3.6-27B}&\multicolumn{5}{c}{GPT-5.3-Codex}\\\cmidrule(lr){3-7}\cmidrule(l){8-12}
Environment&Rejected&Recovered&Applicable&Used&Correct&Gain&Recovered&Applicable&Used&Correct&Gain\\\midrule
Plancraft&1,356&62&48&40&40&32&1,150&576&372&372&290\\
ScienceWorld&972&20&12&12&12&2&130&50&34&30&16\\
CLEVRER&492&0&0&0&0&0&0&0&0&0&0\\
SimPhysQA&308&24&2&2&2&2&132&56&26&26&12\\\midrule
Total&3,128&106&62&54&54&36&1,412&682&432&428&318\\\bottomrule
\end{tabular*}
\end{table*}
\begin{figure}[t]\centering
\begin{tikzpicture}[x=1mm,y=1mm,font=\footnotesize\sffamily]
\node[anchor=west,font=\footnotesize\bfseries\sffamily] at (0,33){\textcolor{Crimson}{A}\quad Original reason for rejection};
\fill[Slate] (1,26) rectangle (12.55,30);\fill[Crimson] (12.55,26) rectangle (35.49,30);\fill[Teal] (35.49,26) rectangle (79,30);
\foreach \x/\n in {6.78/463,24.02/920,57.24/{1,745}}{\node[text=white] at (\x,28){\n};}
\node[anchor=west,font=\scriptsize\sffamily] at (0,23.6){Execution};\node[font=\scriptsize\sffamily] at (24,23.6){Incorrect};\node[font=\scriptsize\sffamily] at (57,23.6){Insufficient support};
\node[anchor=west,font=\footnotesize\bfseries\sffamily] at (0,18.2){\textcolor{Crimson}{B}\quad Outcomes for the same 3,128 proposals};
\node[anchor=east] at (39,13.4){\textcolor{Teal}{Qwen}};\node[anchor=west] at (41,13.4){\textcolor{Crimson}{Codex}};
\foreach \y/\lab/\q/\c/\v in {9/Validated/106/1412/{1,412},4/Applicable/62/682/682,-1/Used/54/432/432,-6/Correct/54/428/428}{
\node at (40,\y){\lab};\fill[Teal] ({30-\q/70.6},\y-1.2) rectangle (30,\y+1.2);\node[anchor=east] at ({30-\q/70.6},\y){\q};
\fill[Crimson] (50,\y-1.2) rectangle ({50+\c/70.6},\y+1.2);\node[anchor=west] at ({50+\c/70.6},\y){\v};}
\end{tikzpicture}
\caption{\textbf{From rejection to prediction.} A shows the first unmet condition. B tracks both constructors on a common count scale from validation to correct use (Table~\ref{tab:replay}).}\label{fig:construction}
\end{figure}
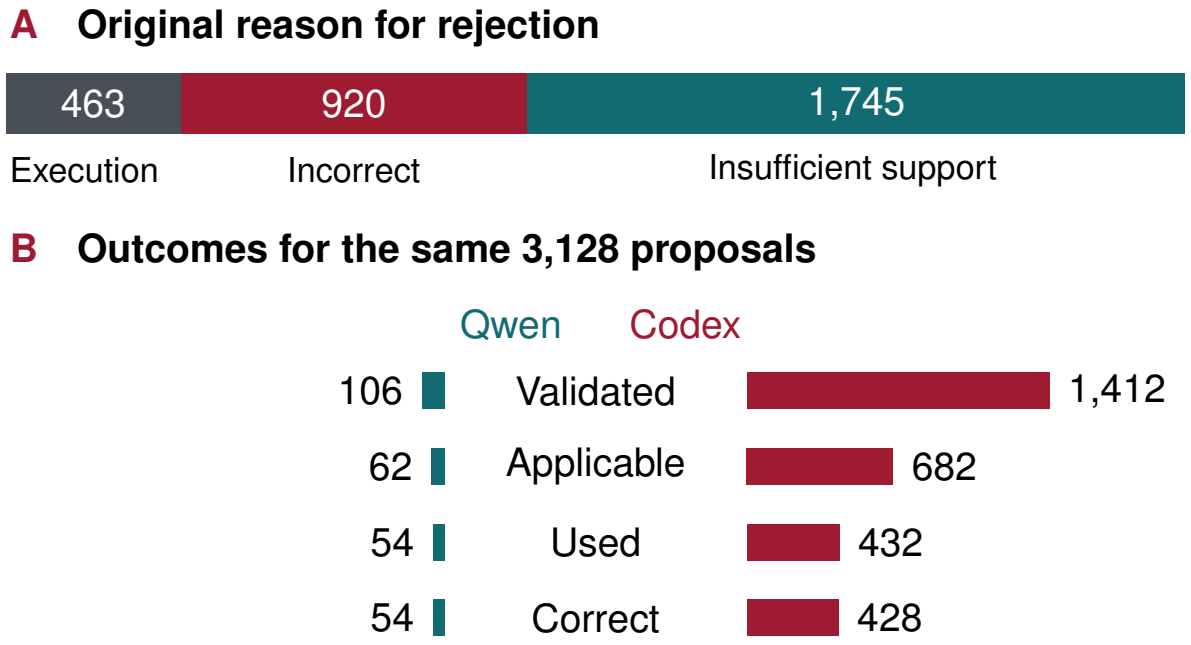
\subsection{RQ2. From imagined tools to executable predictions}
We examined the 3,158 proposals linked to imagined questions to determine where a proposed computation ceases to contribute to a prediction (Figure~\ref{fig:construction}). Of these, 30 passed validation. Appendix~\ref{app:counts} reports admissions by environment (Table~\ref{tab:admissions}) and separates failures by planner (Figure~\ref{fig:fail}). GPT-4.1 obtained 26 admissions from 998 proposals and Llama obtained four from 2,160. GPT-4.1 mini selected exclusively from the catalog. Since the planners determined which computations to propose, their admission rates reflect both the choice of computation and the ability to implement it.\looseness=-1{}
\paragraph{Validation support as a condition for admission.}
Of the 3,128 final rejections, 463 involved loading or execution failures, including 53 with incorrect predictions as well. Another 920 programs executed successfully but made at least one incorrect prediction. The largest category comprised 1,745 programs that ran without error and made no incorrect predictions, yet supplied fewer than three validation answers. Of these, 1,730 supplied none. Reducing the support requirement from three answers to one would therefore admit only 15 additional programs with their outputs held fixed. The same behavior often appeared on both development partitions. Of the 1,730 programs with no validation answers, 1,698 also abstained on every probe example on their final attempt. In 950 cases this pattern persisted across all three attempts. Counting identical final programs once within each model and environment yielded a similar result. Insufficient support accounted for 863 of 1,667 distinct rejected implementations (Appendix~\ref{app:counts}).\looseness=-1{}
\paragraph{Which programs supply an answer?}
The executor ran 22 of the 30 admitted tools and used four to answer two distinct questions (Figure~\ref{fig:trace}). With fallback available, \textsc{ImagineQ} also answered all four correctly. With fallback withheld, it abstained on all four. The direct-use term in Equation~\eqref{eq:bound} thus accounts for zero and four additional correct responses, respectively. Across positive budgets with fallback available, \textsc{ImagineTool} produced 1,014 more correct responses than \textsc{ImagineQ}. Pairs involving a format failure contributed a net gain of 1,180 and pairs with two valid formats a net loss of 166 (Appendix~\ref{app:format}). This decomposition motivates the controlled replay. By retaining the original plan and all responses outside direct use, we can attribute each change in correctness to a recovered tool.\looseness=-1{}
\paragraph{Reconstructing the same computation.}
A program that abstains throughout validation provides little evidence about the usefulness of the underlying specification. Reimplementing the same specification on the same examples tests whether a different constructor can recognize inputs on which the computation applies. Of 1,166 proposals that initially lacked support, none passed after revision by the original constructor. Codex recovered 506 and Qwen recovered 42 with the same examples (Table~\ref{tab:retry} and Appendix~\ref{app:replay}).\looseness=-1{}
\paragraph{Paired comparison across constructors.}
Across all 3,128 rejected proposals, Codex recovered 1,412 (45.14\%) and Qwen recovered 106 (3.39\%). The paired difference was 41.75 percentage points (95\% interval 39.47 to 44.04). Giving each of the 1,356 distinct requests equal weight yielded a difference of 45.72 points. The ordering held for each of the two planners that proposed tools (Appendix~\ref{app:replay}). The 1,730 final programs with no validation answers provide a direct test of the ambiguity in zero coverage. Codex recovered 732 of their specifications with the same development examples and validation rule. At evaluation, 226 of the reconstructed programs supplied the final answer and 223 were correct. These cases link an imagined question to a computation that proved useful even though the original program supplied no validation evidence for it.\looseness=-1{}
\paragraph{Where applicability remains limited.} In CLEVRER, neither constructor recovered a proposal. Of the 100 distinct final Codex programs that passed the probe, 98 abstained on every validation input and two made errors. The minimum support threshold could fall to one without changing any admission. These observations distinguish a lack of predictions from a lack of precision among predictions. They leave open whether the examples contain suitable cases or the programs fail to recognize them.\looseness=-1{}
\paragraph{From validation to prediction.}
Table~\ref{tab:replay} distinguishes the conditions for a reconstructed tool to affect an answer. Of the 1,412 programs that Codex recovered, 728 abstained on the evaluation input and two encountered execution errors. Of the 682 that returned a valid answer, 232 addressed questions that existing operations had resolved and 18 yielded to earlier generated tools. The executor used the remaining 432 answers, of which 428 were correct.\looseness=-1{}
\paragraph{Improvement relative to the original prediction.}
Codex supplied correct answers for 164 previous abstentions and 154 previous errors. Another 110 answers remained correct and four remained incorrect. The 318 gains spanned 98 questions, with 290 gains in Plancraft, 16 in ScienceWorld, and 12 in SimPhysQA. Qwen added 36 correct responses, including 24 corrections. Both replays preserved every previously correct decision. Among the 2,926 decisions with rejected proposals, Codex increased the number of correct answers from 977 to 1,295, a gain of 10.87 percentage points (95\% interval 8.73 to 13.08). These decisions accounted for 3.52\% of all 83,160 decisions. Weighting the conditional gain by this share yields an overall increase of 0.38 points (0.30 to 0.47). With fallback withheld, all 432 direct uses replaced abstentions. The 428 correct answers increased overall accuracy by 0.51 points (0.42 to 0.62). Appendix~\ref{app:impact} reports both constructors under each scoring rule.\looseness=-1{}
\begin{figure}[t]\centering
\begin{tikzpicture}[x=1mm,y=1mm,font=\footnotesize\sffamily]
\node[anchor=west,font=\footnotesize\bfseries\sffamily] at (0,36){\textcolor{Crimson}{A}\quad Changes relative to Frequency};
\fill[Teal] (1,31) rectangle (4,33.6);\node[right] at (4,32.3){Abstention resolved};\fill[Crimson] (40,31) rectangle (43,33.6);\node[right] at (43,32.3){Corrected};
\node[anchor=east] at (14,26.8){Strict};\node[anchor=east] at (14,21.2){Frozen};
\fill[Teal] (15,25) rectangle (57.63,28.6);\node[white] at (36,26.8){406};
\fill[Teal] (15,19.4) rectangle (17,23);\fill[Crimson] (17,19.4) rectangle (42.93,23);\node[white] at (30,21.2){247};\node[right] at (43,21.2){19 resolved};
\node at (64.2,31.8){Lost};\node at (75.2,31.8){Net};\foreach \y/\l/\n in {26.8/8/398,21.2/4/262}{\node at (64.2,\y){$-\l$};\node at (75.2,\y){$+\n$};}
\node[anchor=west,font=\footnotesize\bfseries\sffamily] at (0,15.6){\textcolor{Crimson}{B}\quad Plancraft gain with frozen fallback (pp)};
\foreach \x/\v in {34/0,48/1,62/2,76/3}{\draw[Slate!24] (\x,1.6)--(\x,12.6);\node[below] at (\x,1.6){\v};}
\foreach \y/\lab/\v/\lo/\hi/\c in {10/{Transfer or smelting}/1.946/1.507/2.424/Crimson,4.6/{Crafting grid}/0.047/0/0.102/Teal}{\node[anchor=east] at (33,\y){\lab};\draw[\c,line width=.9pt] ({34+14*\lo},\y)--({34+14*\hi},\y);\fill[\c] ({34+14*\v},\y) circle (.82mm);}
\node[right] at (68,10){1.95};\node[right] at (36,4.6){0.05};
\end{tikzpicture}
\caption{\textbf{Codex hybrid versus Frequency.} A counts corrected errors, resolved abstentions and losses. B reports accuracy gains in percentage points with paired 95\% intervals.}\label{fig:mechanism}
\end{figure}
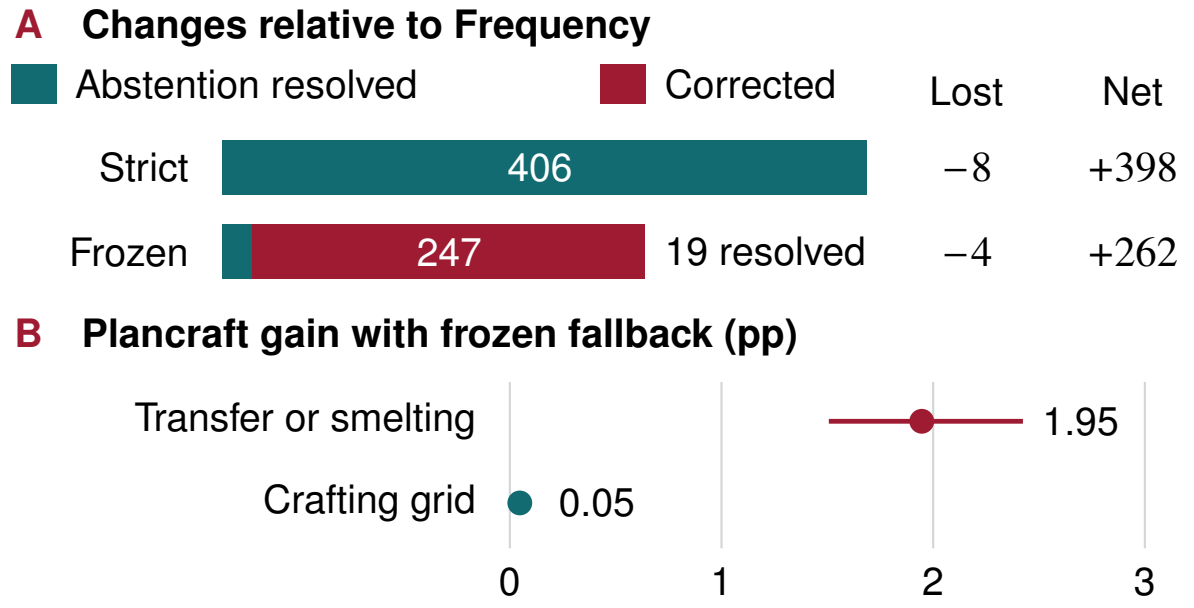
\subsection{RQ3. When does an imagined tool earn a position?}\label{sec:hybridresults}
A program that fills a vacancy may duplicate a prediction that an alternative catalog choice would supply. We therefore compared hybrid acquisition directly with \textsc{Frequency} (Table~\ref{tab:quality}). The original admissions added four correct decisions under strict execution and none with frozen fallback. With Qwen the respective gains were 56 and 30. With Codex, recall rose by 0.558 percentage points (95\% interval 0.451 to 0.677) and 0.368 points (0.282 to 0.463), respectively. At least one program qualified on 1,376 decisions in the Codex hybrid. Catalog tools answered first on 334. Programs supplied 418 answers, of which 414 were correct. The other 624 required fallback or went unanswered.\looseness=-1{}
\paragraph{Extending coverage and correcting errors.} With fallback withheld, the Codex hybrid correctly resolved 406 abstentions, produced four wrong answers in place of abstentions and lost eight correct answers (Figure~\ref{fig:mechanism}A). Coverage increased by 0.56 percentage points (95\% interval 0.46 to 0.68) and precision increased by 0.56 points (0.35 to 0.86). Together these changes raised $F_1$ by 0.81 points (0.65 to 0.99). With frozen fallback, \textsc{Frequency} already answered 97.19\% of questions. The hybrid corrected 247 errors, resolved 19 abstentions correctly and lost four correct answers. Precision rose by 0.37 points (0.28 to 0.47) while coverage changed by 0.015 points ($-0.006$ to $0.038$). The 266 improvements spanned 84 questions from 81 source groups. For 598 decisions, new evidence could change a hosted prediction. Assigning all 598 an incorrect answer still leaves 81 additional correct decisions in this sample (Appendix~\ref{app:hybrid}).\looseness=-1{}
\begin{table}[!t]
\caption{\textbf{Net gains over Frequency.} Left, allocation of Codex tools over 71,280 decisions (expectations for random controls). Right, 17,820 decisions per guidance condition.}\label{tab:guidance}
\centering\footnotesize\setlength{\tabcolsep}{1.7pt}
\begin{tabular*}{\linewidth}{@{\extracolsep{\fill}}lrr@{\hspace{7pt}}lrr@{}}\toprule
Allocation & Strict & Frozen & Guidance & Strict & Frozen\\\cmidrule(r){1-3}\cmidrule(l){4-6}
First admitted &$+398$&$+262$& Neither &$+76$&$+48$\\
Empty position &$-16$&$-13$& Acquisition &$+123$&$+86$\\
Random eligible &$-9.53$&$-9.15$& Answering &$+76$&$+47$\\
Random removal &$+392$&$+245.75$& Both &$+123$&$+81$\\\bottomrule
\end{tabular*}
\end{table}
\paragraph{Opportunity cost.} On 940 decisions the program displaced a catalog tool. These substitutions accounted for 272 of the 398 net gains under strict execution and 164 of 262 with frozen fallback. The remaining 436 decisions used spare capacity. Leaving the position empty or choosing a random catalog tool reduced the number of correct answers under both rules (Table~\ref{tab:guidance}). Retaining the program and randomizing which tool it displaced preserved most of the gain. The computation added thus mattered more here than the particular catalog choice it displaced.\looseness=-1{}
\paragraph{Variation across tasks.} Plancraft contributed 252 additional correct answers with frozen fallback. Inventory transfers accounted for 158 and smelting for 83. Together these less frequent operations (Figure~\ref{fig:mechanism}B) gained 1.95 points, compared with 0.05 for common crafting grid operations. The difference remained 1.39 points (1.00 to 1.82) at budgets requiring displacement. ScienceWorld gained 12 answers, CLEVRER admitted no tools, and SimPhysQA lost two. The contrasting outcomes distinguish a setting in which no program qualifies from one in which a qualifying program can displace a useful operation.\looseness=-1{}
\paragraph{Guidance at acquisition and at answering.} Acquisition guidance increased the hybrid's advantage under both execution rules, whether or not the answering model received guidance (Table~\ref{tab:guidance}). In the original plans, acquisition guidance also increased the gain from Codex reconstruction by 0.202 points (0.080 to 0.329). Guidance can change which specifications enter reconstruction. The comparison therefore measures the benefit of the resulting set of programs (Table~\ref{tab:hetero}).\looseness=-1{}
\begingroup
\titleformat{\subsection}[runin]{\normalsize\bfseries}{\thesubsection}{.42em}{}[.]
\titlespacing*{\subsection}{0pt}{4pt}{.42em}
\section{Discussion}\label{sec:discussion}
\subsection{Recurring demand and specialized computation}
An agent that anticipates the question more accurately can still select the same tools. Equation~\eqref{eq:gain} identifies when the observation changes the preferred allocation. The coverage and precision comparison in Table~\ref{tab:quality} explains why a different allocation can improve reliability among answered questions yet reduce the fraction of all questions answered correctly. Many questions share the same operations, so past demand can identify a useful set of catalog tools without anticipating the specific question. A less frequent operation can still be valuable when the observation identifies a situation in which it applies. In Plancraft the agent observes the action before it sees the candidate inventories. That action can identify a need to reason about smelting even when smelting accounts for few development cases. The hybrid policy preserves most of the catalog ranking while allowing an imagined question to motivate a program for that transition.\looseness=-1{}
\subsection{Applicability of an imagined tool}
The environments differ in the evidence available to establish when a rule applies. In Plancraft, the observed action identifies a transition, and the answer choices supply candidate inventories. A rule for smelting can check the quantities in the affected slots and verify that the other slots remain unchanged. A program can perform this computation correctly for one inventory arrangement yet abstain on other arrangements. A second implementation can extend its coverage by recognizing the same transition across arrangements. The concentration of gains in Plancraft is consistent with the availability of these observable constraints. In CLEVRER, the same motion segment can support questions about an attribute, a future event, or a counterfactual. The near-universal abstention of programs that passed the probe leaves the boundary of each rule's applicability unresolved (Appendix~\ref{app:replay}). This pattern motivates feedback that identifies the conditions for applying a rule. An independently verified example requiring the rule, paired with a similar example on which the rule should abstain, would allow a direct test of whether such feedback improves coverage while preserving accuracy. Aggregate counts alone leave these conditions unspecified.\looseness=-1{}
\subsection{The alternative determines the benefit}
The original plan and the hybrid offer different alternatives to a generated prediction. Filling a vacancy often supplies the first answer to a question. When the frequency ranking already makes a fallback prediction available, the same program can contribute by correcting an error. It can also reproduce a correct answer, as occurred in 110 decisions under the original plan. A program's contribution depends on which questions reach it and what the agent would otherwise predict. Equation~\eqref{eq:exchange} suggests why the hybrid lost a small number of correct answers on SimPhysQA. Displacing one operation can interrupt a chain of dependencies required for a physical prediction.\looseness=-1{}
\section{Limitations}\label{sec:limits}
The hybrid replay estimates the value of reallocating recorded programs. A planner that knows the frequency ranking during generation may propose different tools. The budget fixes the number of additions, while construction and validation require extra computation. Our intervals condition on the recorded generations and development split. The Plancraft family analysis is exploratory. Frequency, task structure and program availability vary together, so the comparison cannot isolate the effect of frequency alone. Validation establishes agreement with development examples, which may admit several interpretations of the same specification. In particular, checking a candidate state can require less information than generating the state itself. Our conclusions concern the contribution of individual operations to simulation QA. The distribution of gains motivates further study of continuous dynamics and of settings in which an agent retains its tools across scenarios.\looseness=-1{}
\section{Conclusion}\label{sec:conclusion}
When agents prepare an executable world model before seeing the question, past demand helps them acquire operations that serve many questions. Imagining questions provides a complementary way to specify computations that the catalog lacks. Holding these specifications fixed revealed that a different implementation could turn previously silent programs into correct predictions. A hybrid policy that allocates a position after validation extended coverage and improved precision under strict execution. With fallback available, most of its gains came from correcting errors. The concentration of gains on less frequent Plancraft transitions identifies a setting in which specialized programs can improve a model that already serves recurring requirements well.\looseness=-1{}
\endgroup
\endgroup
\begingroup\paragraph{Acknowledgements.}\label{sec:acknowledgements}
This research was supported by the MIND Lab at the University of Alabama. Any opinions, findings, conclusions, or recommendations expressed in this material are those of the authors and do not necessarily reflect the views of the MIND Lab or the University of Alabama.
\par\endgroup
\clearpage
\begingroup\linespread{1.0}\normalsize\selectfont
\setlength{\bibsep}{5pt plus 2pt minus 2pt}
\bibliographystyle{unsrtnat}
\bibliography{references}
\endgroup
\clearpage
\onecolumn
\appendix
\setlength{\parskip}{1.5pt}
\begingroup
\setlength{\abovedisplayskip}{4pt plus 1pt minus 1pt}
\setlength{\belowdisplayskip}{4pt plus 1pt minus 1pt}
\setlength{\abovedisplayshortskip}{2pt}
\setlength{\belowdisplayshortskip}{3pt plus 1pt minus 1pt}
\section{Decision criteria for building an executable world model}\label{app:value}
We derive the selection and construction criteria in Section~\ref{sec:method} under a common objective, the probability of a correct answer after question revelation. The distinction between a tool and a toolset matters for both derivations. A measurement of a predicted state can have zero value in isolation and positive value in combination with a transition model. We therefore allow the value of a tool to depend on every other operation available to the executor.

\subsection{Value of conditioning acquisition on the scenario}
Fix $\mathcal C$, $T_0$, $K$, the fallback condition $b$, and the executor. The family $\mathcal F$ of feasible catalog toolsets is finite. A randomized choice independent of $x$ achieves a weighted average of the values of fixed sets, bounded above by their maximum. Hence an optimal such policy chooses $T^*\in\arg\max_{T\in\mathcal F}\mathbb E_I[V_b(T\mid I)]$. Conditional on $I$, the same argument bounds the value of a randomized scenario-dependent choice by the best set for that observation. Selecting a maximizer at each $I$ attains the bound. Subtracting the two optima gives the quantity in Equation~\eqref{eq:gain},
\begin{equation}\label{eq:info}
 \mathbb E_I\!\left[\max_{T\in\mathcal F} V_b(T\mid I)\right]-\max_{T\in\mathcal F}\mathbb E_I[V_b(T\mid I)]
 =\mathbb E_I\!\left[\max_{T\in\mathcal F}V_b(T\mid I)-V_b(T^*\mid I)\right]\ge 0.
\end{equation}
The integrand on the right of Equation~\eqref{eq:info} is nonnegative. Equality holds if and only if $T^*$ remains optimal almost surely, including ties. Thus a change in the conditional distribution of questions can leave the optimal acquisition unchanged. The comparison with \textsc{Frequency} uses a feasible ranking of individual tools by estimated demand. Since neither this ranking nor the choices of \textsc{ImagineQ} are assumed optimal, their empirical difference measures the performance of two policies and need not equal the value of information.

\subsection{Expected return from a proposed computation}
Let $S$ contain all operations that remain fixed. A catalog choice $a$ gives $T_a=S\cup\{a\}$. A proposal $u$ gives $T_u=S\cup\{g\}$ if construction and admission succeed, and $T_u=S$ otherwise. Let $p$ denote the probability of admission given $I,S,u$ under the construction procedure. Denote by $v_+$ the expected value in Equation~\eqref{eq:demand} conditional on admission, averaging over the admitted implementations. Write $v_0=V_b(S\mid I)$ and $v_a=V_b(T_a\mid I)$. We use the notation of Equation~\eqref{eq:criterion}. Assume that, conditional on $I$, the randomness used to choose and construct tools is independent of the evaluation question and outcome. Hold the executor and all other tools fixed. Then the expected change from proposing $u$ instead of choosing $a$ is
\begin{equation}\label{eq:replace}
 \mathbb E[V_b(T_u\mid I)\mid I,S,u]-v_a
 =p(v_+-v_0)-(v_a-v_0).
\end{equation}
To obtain Equation~\eqref{eq:replace}, condition on admission. With probability $p$ the executor has the additional program, and otherwise it has only $S$. Subtract $v_a$ from $pv_++(1-p)v_0$ and collect terms. When $p=0$, the first product is zero by convention. If $v_+>v_0$, the proposal improves expected accuracy exactly when $p>(v_a-v_0)/(v_+-v_0)$. If no catalog tool would have filled the slot, set $v_a=v_0$. If the proposal displaces a useful tool, the gain conditional on success must compensate for failed construction. We impose no monotonicity assumption. An operation that returns an incorrect answer before a reliable alternative can reduce accuracy. Equation~\eqref{eq:replace} concerns a particular proposal conditional on its context and retained tools. An admission rate pooled across scenarios averages over different specifications and sets $S$. It cannot supply the admission probability for an arbitrary proposal. The original planning records also allow the policies to change multiple positions simultaneously. These features motivate a decomposition of observed differences that requires no estimate of the displaced tool's value.

\subsection{Direct use and changes in correctness}
For fixed $b$, let $n_{10}$ count direct-use pairs on which only the construction policy is correct, and $n_{01}$ those on which only the comparison policy is correct. Pairs with identical correctness contribute zero. Therefore
\begin{equation}\label{eq:discordant}
 n\Delta_{\rm use}=n_{10}-n_{01},\qquad
 n|\Delta_{\rm use}|\le n_{10}+n_{01}\le\sum_i U_i.
\end{equation}
Equality in the outer bound of Equation~\eqref{eq:discordant} requires every direct use to change correctness in the same direction. In the original policy comparison with fallback available, both policies answered all four direct-use pairs correctly, giving $n_{10}=n_{01}=0$. With fallback withheld the same pairs give $n_{10}=4$ and $n_{01}=0$, attaining the bound. In both cases, differences outside direct use remain unrestricted. In the reconstruction replay under the original plan, we preserve those responses, so their contribution is zero. In the hybrid replay, a displaced catalog operation can change the answer even when the new program abstains.

\subsection{Identifiability of applicability from validation support}
Let $R$ contain the inputs on which a specification should apply and $B$ those on which the implementation returns an answer. Validation measures $|\mathcal V\cap B|$ and the correctness of the answers in that intersection. An empty intersection is compatible with a rule of exactly the intended scope ($B=R$, $\mathcal V\cap R=\varnothing$) and with a rule that abstains on relevant cases ($B=\varnothing$, $\mathcal V\cap R\ne\varnothing$). Independent labels for membership in $R$ would distinguish these cases. Reconstruction offers a narrower test. A successful implementation exhibits a set of inputs on which a program constructed from the same request can meet the admission criterion. It establishes feasibility under that criterion while leaving the full extent of $R$ undetermined.
\endgroup
\clearpage
\linespread{1.04}\selectfont
\section{Task definitions, information restrictions, and scoring}\label{app:data}
\subsection{Source groups and data partitions}
The reference outcome, the observation available for acquisition, and the inputs to an executing tool play distinct roles. We specify them separately for each task below. The source groups in Table~\ref{tab:env} also determine the assignment of initial tools and the unit of resampling. This preserves the association among questions about the same trajectory, scene, or task variation.

\paragraph{Plancraft and ScienceWorld.} We use multiple-choice transition records from the \href{https://huggingface.co/datasets/cindermond/nesys-world-model-benchmark}{NeSyS world-model benchmark}~\citep{nesys}. The development pools contain 876 Plancraft and 497 ScienceWorld records. We exclude Plancraft pilot trajectories and single-choice evaluation items. Plancraft specifies an inventory and an action with source and destination slots. ScienceWorld specifies the task context, the current action, and up to 3,500 trailing characters of interaction history. The agent commits to its tools before receiving the candidate outcomes. At execution it must select the index of the reference successor. A program that checks the consistency of each candidate with an observed action can therefore contribute even when it generates no inventory or text itself.

\paragraph{CLEVRER.} We use 689 development questions and evaluate on disjoint scenes from the official validation partition~\citep{clev}. The planner observes object attributes, the length of the motion segment, and its first and last two frames. The executor receives the observed segment and the question, including any candidate choices. It returns a set of indices or a normalized text answer. The use of structured annotations fixes the perceptual input, allowing the evaluation to focus on reasoning about the scene. Later frames and future collision labels remain unavailable to the agent.

\paragraph{SimPhysQA.} Each of the two physical systems contributes 100 training trajectories and 25 validation trajectories~\citep{zi2026simphysqa}. We permute the training groups within each system with seed 41, assigning 75 to fitting and 25 to development. The original 25 validation trajectories per system supply the final evaluation questions. The controller and known events are public. The target quantity, requested time and intervention branch enter at execution. For numerical targets we require matching dimensions and $\|\hat y-y^*\|_\infty\leq\epsilon_{\rm abs}+\epsilon_{\rm rel}\|y^*\|_\infty$, using the two tolerances attached to the target. Boolean targets require exact agreement.
\begin{table}[!ht]
\centering\small
\caption{Execution contracts. The two rightmost columns count evaluated development examples per program reaching the corresponding stage. Counts vary with the probe selection and choice filtering.}\label{tab:contract}
\begin{tabularx}{\linewidth}{@{}lXXrr@{}}\toprule
Domain & Permitted inputs at execution & Output and scoring rule & Probe & Validation\\\midrule
Plancraft & Inventory text, action, candidate states & Index of correct next inventory &190 or 195&209\\
ScienceWorld & Context, history, current action, candidate outcomes & Index of correct outcome &300&146\\
CLEVRER & Initial objects, observed motion, revealed question and choices & Set of indices or normalized text &300&217\\
SimPhysQA & Public motion, controller, events, target, time and branch & Boolean, scalar or vector within the specified tolerance &174&76\\\bottomrule
\end{tabularx}
\end{table}
\subsection{Initial toolsets and estimation of development demand}
We compute a SHA-256 digest for each catalog operation using a compact, sorted-key JSON object with fields \texttt{dataset}, \texttt{group}, \texttt{op} and \texttt{seed} (41). We sort by digest and retain half the catalog, rounding ties to even. This gives 6 of 12 tools for Plancraft, 6 of 13 for ScienceWorld, 6 of 12 for CLEVRER, 3 of 6 for the arm and 4 of 7 for the load. An acquisition budget can exceed the remaining number of catalog operations. We never pad the selected list. For \textsc{Frequency}, deterministic rules count the operations required by up to 1,000 development cases per nonphysical environment. Plancraft distinguishes smelting, grid placement and other transfers. ScienceWorld maps action verbs to transition families. CLEVRER uses the development question to distinguish attributes, collisions, prediction and object removal. The rules can count hosted inference. For SimPhysQA we count operations on the dependency path of each development target. The policy ranks eligible identifiers by decreasing count and breaks ties by identifier. The evaluation question never contributes to these counts.

\subsection{Execution order and attribution of the final answer}
Table~\ref{tab:contract} specifies the information available to generated programs at execution. In Plancraft and ScienceWorld, catalog rules precede generated programs. If neither resolves the question, the executor attempts available exact lookup, nearest-transition retrieval, and hosted inference in that order. Exact lookup remains eligible under both fallback conditions. In CLEVRER a scene rule can supply the answer before a generated program executes. Evidence from the program can also inform a later hosted response. In SimPhysQA the executor first checks the dependency path for the target, including numerical integration for the load or a fitted transition for the arm and the required readouts. An unresolved target permits a generated answer before direct physical prediction. We attribute direct use to the program that supplies the selected response.
\clearpage
\section{Instructions for imagining questions and constructing tools}\label{app:prompt}
\subsection{Information supplied to the planner}
We use \texttt{openai/gpt-4.1}, \texttt{openai/gpt-4.1-mini}, and \texttt{meta-llama/llama-3.3-70b-instruct}. The planner receives the environment identifier, public observation, installed operation identifiers, eligible tool descriptions, and acquisition budget. We set temperature to zero, allow up to 900 output tokens, and permit one format correction. Identical cache keys allow reuse of a response. We reproduce the planning instructions below with normalized spacing and monospaced field names.
\begin{contributionsbox}
\textbf{Direct.} Choose up to the budget of distinct eligible operation IDs for a future question. Return a JSON object with \texttt{\string"operation\_ids\string"} in priority order.

\smallskip\textbf{ImagineQ appends the following instruction to Direct.} First anticipate 1 to 3 specific questions about the observation. Include \texttt{\string"questions\string"}, a list of objects with \texttt{\string"text\string"} and \texttt{\string"operation\_ids\string"}. Link every requested operation to at least one anticipated question.
\end{contributionsbox}
\begin{contributionsbox}
\textbf{ImagineTool.} Choose up to the budget of distinct operations for a future question. First anticipate 1 to 3 specific questions about the observation. Include \texttt{"questions"}, a list of objects with \texttt{"text"}, \texttt{"operation\_ids"} and \texttt{"new\_tool"}. In \texttt{"operation\_ids"} list the available or eligible operation IDs that question needs. If no listed operation can compute what that question needs, set \texttt{"new\_tool"} to an object with \texttt{"name"} (snake\_case), \texttt{"computes"} (what it derives from the public state, the action and the candidate next states) and \texttt{"why\_not\_covered"}; otherwise set \texttt{"new\_tool"} to null. Also return \texttt{"operation\_ids"}: eligible IDs and \texttt{"new:<name>"} entries for your new tools, together in priority order. A new tool is written and tested on development data before the question is revealed; it takes a budget slot only if it passes. Link every requested operation to at least one anticipated question.
\end{contributionsbox}
In the original policy the planner ranks requests, whereas the executor installs programs only after validation. To translate a ranking into reservations, the procedure filters entries, removes duplicates in order, and considers at most the first $K$ remaining entries. Each shortlisted entry requires a link to an imagined question, and proposed names must identify distinct definitions. In the original allocation, rejection leaves the position vacant. The original plan can therefore contain fewer than $K$ additions in Equation~\eqref{eq:budget} even when the planner submits a longer list. Under hybrid acquisition, the agent fills the positions available after validation from the frequency ranking.

\subsection{Factorial variation in planning and answering instructions}
The two instructions below vary independently. The baseline uses neither instruction. The two single-instruction conditions add guidance at acquisition or at answering, and the fourth condition uses both. Answering guidance reaches the hosted predictor only when the executor invokes it. The planner receives no information from the subsequent answering request.
\begin{contributionsbox}
\textbf{Acquisition.} Inspect the observed state, known actions and changes over time. Identify which missing operations can compute useful consequences. Prefer specific executable operations where the observations support them.

\smallskip\textbf{Answering.} Check each proposed answer against the observed state and executed operation outputs. Distinguish measured values from approximations. Abstain when the evidence leaves the answer unresolved.
\end{contributionsbox}

\subsection{From an imagined question to a program request}
The planner returns each imagined question and the corresponding specification together. We associate each requested program with its linked question, the proposed name, the computation, and the reason the catalog lacks that computation. The constructor also receives the first 3,000 characters of the serialized public observation and up to six labeled development examples. The original planning model generates code at temperature zero with a 2,400-token output limit. We verify the presence of the linked question in the request. This establishes what information the constructor received without imposing a temporal interpretation on the planner's joint response. The system instruction requests a deterministic Python operation with a dictionary return value. Its \texttt{answer} field contains the domain output or \texttt{None} when the rule does not apply or the evidence is insufficient. Its \texttt{evidence} field contains a JSON-serializable dictionary. The prompt specifies the domain signature, answer type, and permitted helpers. We extract the first fenced code block or, in the absence of a fence, the stripped reply. The constructor has no access to evaluation alternatives. At execution the generated function can inspect them under the conditions in Table~\ref{tab:contract}.

\section{Development evidence, revision, and program evaluation}\label{app:counts}
\subsection{Construction of probe and validation sets}
We partition development data by source group before selecting examples. We sort groups by the SHA-256 digest of the group identifier under \texttt{rule\_holdout} with seed 41 and the serialization in Appendix~\ref{app:data}. The first 30\% of groups, rounded to the nearest integer, constitute validation. From the remainder we prioritize examples matching the public observation by the signatures in Table~\ref{tab:sig}. The probe includes up to 150 matching records and then fills remaining positions in record order to a maximum of 300. We omit single-choice transitions from scoring. Examples supplied to the constructor may occur in the probe. The constructor receives no labeled validation examples.
\begin{table}[!ht]\centering\small
\caption{Matching development examples to the public observation. Signature matching changes which examples appear first. A program must still abstain when a record falls outside its intended scope.}\label{tab:sig}
\begin{tabularx}{\linewidth}{@{}lXX@{}}\toprule
Environment & Matching information & Information withheld during construction\\\midrule
Plancraft & Move or smelt and classes of source and destination slots & Candidate inventories and correct index\\
ScienceWorld & First word of the lowercased action & Candidate observations and correct index\\
CLEVRER & Question type when available, otherwise a heuristic based on the available text & Evaluation question, alternatives and later events\\
SimPhysQA & Physical system, with development records further indexed by target & Requested target, time, branch and answer\\\bottomrule
\end{tabularx}\end{table}

\paragraph{Execution and revision.} We run each batch in an isolated process with restricted imports and no candidate access to files or the network. The time limit for $r$ inputs is $20+\lfloor 2r/50\rfloor$ seconds. We check the return type before scoring. A load failure supplies a diagnostic to the next construction request. For a program that loads, probe feedback reports counts of answers, errors, and incorrect predictions, together with up to three failing examples. Validation feedback gives aggregate counts and the minimum support requirement. On each retry the constructor receives the previous reply and feedback and must provide a complete replacement program.

\subsection{Admissions by planner and environment}
\begin{table}[!ht]
\caption{\textbf{Tool admission.} Each entry gives admissions divided by proposed tools. GPT-4.1 mini proposed none, so its conditional admission rate is undefined.}\label{tab:admissions}
\centering\small
\begin{tabular*}{\linewidth}{@{\extracolsep{\fill}}lrrr@{}}\toprule
Environment & GPT-4.1 & Llama & Combined\\\midrule
Plancraft&12/232&0/1,136&12/1,368\\
ScienceWorld&6/362&0/616&6/978\\
CLEVRER&0/276&0/216&0/492\\
SimPhysQA&8/128&4/192&12/320\\\midrule
Total&26/998&4/2,160&30/3,158\\\bottomrule
\end{tabular*}
\end{table}
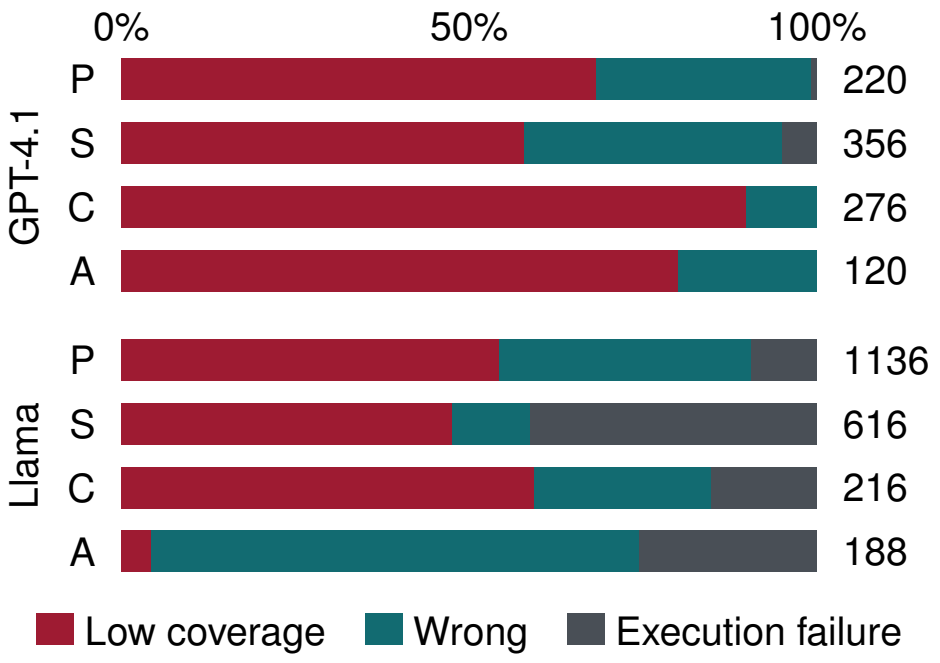
\begin{figure}[!ht]
\centering
\begin{tikzpicture}[x=.046cm,y=.422cm,font=\footnotesize\sffamily]
\foreach \lab/\y/\l/\w/\n in {P/8/150/68/220,S/7/206/132/356,C/6/248/28/276,A/5/96/24/120,P/3.6/616/412/1136,S/2.6/293/69/616,C/1.6/128/55/216,A/.6/8/132/188}{
\fill[Slate] (0,\y) rectangle (100,\y+.65);
\fill[Teal] (0,\y) rectangle ({(\l+\w)/\n*100},\y+.65);
\fill[Crimson] (0,\y) rectangle ({\l/\n*100},\y+.65);
\node[anchor=east] at (-1,\y+.32) {\lab};
\node[anchor=west] at (101,\y+.32) {\n};}
\node[rotate=90] at (-14,6.82){GPT-4.1};\node[rotate=90] at (-14,2.42){Llama};
\foreach \x in {0,50,100}{\node at (\x,9.15){\x\%};}
\end{tikzpicture}\\[-1pt]
{\footnotesize\sffamily\textcolor{Crimson}{\rule{7pt}{6pt}} Low coverage\quad\textcolor{Teal}{\rule{7pt}{6pt}} Wrong\quad\textcolor{Slate}{\rule{7pt}{6pt}} Execution failure}
\caption{\textbf{Final outcomes of rejected proposals.} Each bar partitions one model's rejections in Plancraft (P), ScienceWorld (S), CLEVRER (C), or SimPhysQA (A). Counts at right give the number of proposals. Low coverage denotes insufficient validation support in programs that made no incorrect predictions and ran successfully.}\label{fig:fail}
\end{figure}

\paragraph{Variation within a common environment.}
The two planners exhibited different behavior on the same SimPhysQA validation set (Figure~\ref{fig:fail}). Insufficient support accounted for 96 of 120 GPT-4.1 rejections and eight of 188 Llama rejections. Llama made incorrect predictions without execution failures in 132 cases. The number of available trajectories alone cannot explain this variation. Both the proposed targets and the conditions under which the implementations returned predictions could differ between planners.

\subsection{Mutually exclusive outcomes and attempt counts}
We classify the last stage reached by the program. A load failure ends evaluation. For a program that loads, an execution or output error takes precedence over an incorrect answer. Table~\ref{tab:reject} preserves the mixed cases within the execution category. Among programs with no execution errors we distinguish those making at least one wrong prediction from those meeting the accuracy requirement but supplying fewer than $m$ validation answers. This order makes the categories exhaustive for rejected programs.
\begin{table}[!ht]\centering\small
\caption{Final outcomes among rejected proposals. The first three columns of counts represent implementation failures. Wrong predictions in the next two columns exclude execution failures. The last two validation categories contain only error-free attempts.}\label{tab:reject}
\begin{tabular*}{\linewidth}{@{\extracolsep{\fill}}llrrrrrrrr@{}}\toprule
&&\multicolumn{3}{c}{Implementation}&\multicolumn{2}{c}{Wrong answer}&\multicolumn{2}{c}{Validation answers}&\\\cmidrule(lr){3-5}\cmidrule(lr){6-7}\cmidrule(lr){8-9}
Model&Environment&Load&Error only&Mixed&Probe&Validation&Zero&One or two&Total\\\midrule
GPT-4.1&Plancraft&2&0&0&68&0&146&4&220\\
&ScienceWorld&14&0&4&122&10&200&6&356\\
&CLEVRER&0&0&0&28&0&248&0&276\\
&SimPhysQA&0&0&0&24&0&96&0&120\\\addlinespace
Llama&Plancraft&15&77&16&409&3&616&0&1,136\\
&ScienceWorld&8&240&6&65&4&288&5&616\\
&CLEVRER&7&16&10&55&0&128&0&216\\
&SimPhysQA&6&25&17&132&0&8&0&188\\\midrule
&Total&52&358&53&903&17&1,730&15&3,128\\\bottomrule
\end{tabular*}\end{table}
The 3,128 rejected proposals account for 9,384 attempts. The 30 admissions account for another $20+2(6)+3(4)=44$, giving 9,428 recorded attempts. These are logical attempts, some of which can reuse cached replies. Of the final rejections, 1,354 stopped at the probe and 1,774 reached validation. Among the latter, 12 encountered execution errors, 17 made wrong predictions without an execution error and 1,745 lacked support. Counting identical final source strings once within each model and environment leaves 387 GPT-4.1 and 1,280 Llama implementations. Textually different programs can implement the same rule.

\paragraph{Sensitivity to the support threshold.} With the final programs held fixed, reducing $m$ from three to one in Equation~\eqref{eq:admit} would change the status of the 15 programs in the penultimate column of Table~\ref{tab:reject}. The count would rise from 30 to 45 admissions, or from 0.95\% to 1.42\%. This calculation does not replay the revision policy. Earlier stopping could change the final program, and a different threshold could change the feedback the constructor received.
\begingroup
\renewcommand{\arraystretch}{0.89}
\setlength{\intextsep}{5pt plus 1pt minus 1pt}
\setlength{\abovedisplayskip}{4pt}
\setlength{\belowdisplayskip}{4pt}
\section{Estimation of policy effects and sensitivity to the evaluation population}\label{app:grid}
\subsection{Units of observation and paired resampling}
A question identifies a prediction target. A decision identifies that question together with one planner, instruction condition, and budget. We obtain $990\times3\times4\times7=83{,}160$ decisions per policy. Each policy yields two scores per decision because the executor records the source of its response. The four original policies therefore yield 665,280 scores. Removing the zero-budget control leaves 24 decisions per question and model, or 71,280 paired decisions for each contrast. We exclude alternative fallback predictors. The number of questions remains 990 throughout. For each contrast we align the question within its environment, the model, the instruction condition, the budget, and the fallback condition. Within source group $j$, let $n_j$ count eligible pairs and $d_j$ sum the changes in correctness. Within each environment we draw source groups with replacement, preserving the number of contributing groups. If group $j$ occurs $w_j$ times, its entire collection of paired decisions receives multiplicity $w_j$. The replicate difference in percentage points is
\begin{equation}\label{eq:boot}
 100\,\frac{\sum_j w_j d_j}{\sum_j w_j n_j}.
\end{equation}
Equation~\eqref{eq:boot} gives each decision equal weight while retaining the dependence among decisions from a common source. For a pooled policy comparison we sample independently within each environment before summing the contributions. We initialize the released routine with seed 29 and use order statistics 250 and 9,750 of 10,000 replicates, counting from one. The intervals quantify variation across sources conditional on recorded model responses. Table~\ref{tab:loss} includes 196 GPT-4.1 groups and 148 Llama groups. Requiring two valid formats excludes four GPT-4.1 and 1,566 Llama decisions from the subset with rejections. The zero-budget control provides a check on attribution. With identical available tools, \textsc{Frequency}, \textsc{Direct}, and \textsc{ImagineQ} each answered 3,510 of 11,880 cases correctly. The separately recorded \textsc{ImagineTool} evaluations yielded 3,492 correct answers (Table~\ref{tab:bybudget}). Acquisition cannot explain this difference. We consequently distinguish comparisons of recorded policies from the paired replay in which we preserve the original response whenever a recovered tool supplies no answer.

\subsection{Model comparisons and acquisition budgets}
\begin{table}[!ht]
\caption{\textbf{Accuracy in simulation QA by acquisition policy.} We report percentages with fallback available over four instruction conditions and six positive budgets. F ranks tools by development frequency, D selects directly, Q imagines questions, and T imagines questions and tools. Paired differences use unrounded scores and report percentage points with 95\% source-group bootstrap intervals. Bold indicates the highest observed accuracy in each row.}\label{tab:policy}
\centering\small
\begin{tabular*}{\linewidth}{@{\extracolsep{\fill}}llrrrrrr@{}}\toprule
Model & Environment & F & D & Q & T & Q $-$ D & T $-$ Q\\\midrule
GPT-4.1 & Plancraft & \textbf{52.42}&38.41&37.11&36.84&$-1.29\ [-1.93,-0.67]$&$-0.28\ [-1.05,0.49]$\\
& ScienceWorld &\textbf{43.60}&33.38&34.11&36.32&$0.73\ [-0.58,2.09]$&$2.21\ [0.13,4.34]$\\
& CLEVRER &\textbf{44.21}&27.19&23.31&23.27&$-3.88\ [-5.29,-2.48]$&$-0.04\ [-0.79,0.83]$\\
& SimPhysQA &\textbf{55.33}&53.50&54.00&52.75&$0.50\ [-0.17,1.42]$&$-1.25\ [-3.17,-0.08]$\\\addlinespace[1.5pt]
GPT-4.1 mini & Plancraft &\textbf{49.11}&39.42&35.39&35.57&$-4.03\ [-4.88,-3.21]$&$0.18\ [-0.80,1.10]$\\
& ScienceWorld &\textbf{46.35}&38.14&34.43&35.46&$-3.72\ [-5.04,-2.45]$&$1.03\ [-1.22,3.23]$\\
& CLEVRER &\textbf{49.83}&31.08&23.60&26.15&$-7.48\ [-9.33,-5.75]$&$2.54\ [1.19,4.06]$\\
& SimPhysQA &\textbf{55.33}&50.33&47.83&47.08&$-2.50\ [-4.67,-0.58]$&$-0.75\ [-3.50,1.92]$\\\addlinespace[1.5pt]
Llama 3.3 70B & Plancraft &\textbf{43.57}&25.81&10.99&14.67&$-14.83\ [-16.84,-12.89]$&$3.68\ [2.37,4.94]$\\
& ScienceWorld &\textbf{33.55}&20.25&4.81&13.02&$-15.44\ [-18.58,-12.39]$&$8.20\ [6.35,10.25]$\\
& CLEVRER &\textbf{44.71}&14.10&3.35&3.00&$-10.75\ [-13.38,-8.48]$&$-0.35\ [-1.65,0.85]$\\
& SimPhysQA &\textbf{55.33}&32.00&11.17&11.17&$-20.83\ [-26.75,-15.00]$&$0.00\ [-3.50,3.42]$\\\bottomrule
\end{tabular*}
\end{table}
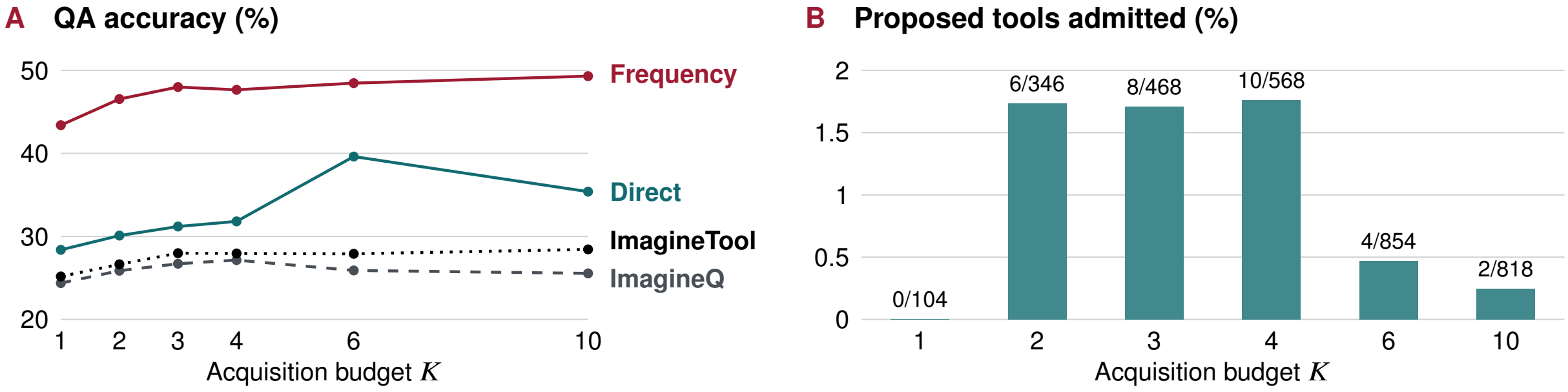
\begin{figure}[!ht]
\centering
\begin{tikzpicture}[x=1mm,y=.85mm,font=\footnotesize\sffamily]
\node[anchor=west,font=\small\sffamily\bfseries] at (0,36){\textcolor{Crimson}{A}\quad QA accuracy (\%)};
\node[anchor=west,font=\small\sffamily\bfseries] at (82,36){\textcolor{Crimson}{B}\quad Proposed tools admitted (\%)};
\foreach \h/\lab in {0/20,10/30,20/40,30/50}{\draw[Slate!25] (7,\h)--(61,\h);\node[left] at (7,\h){\lab};}
\foreach \x/\k in {7/1,13/2,19/3,25/4,37/6,61/10}{\node[below] at (\x,0){\k};}
\draw[Crimson,line width=.85pt,solid] (7,23.401)--(13,26.549)--(19,27.997)--(25,27.660)--(37,28.468)--(61,29.310);
\fill[Crimson] (7,23.401) circle (.51mm);\fill[Crimson] (13,26.549) circle (.51mm);\fill[Crimson] (19,27.997) circle (.51mm);\fill[Crimson] (25,27.660) circle (.51mm);\fill[Crimson] (37,28.468) circle (.51mm);\fill[Crimson] (61,29.310) circle (.51mm);
\node[anchor=west,text=Crimson,font=\footnotesize\sffamily\bfseries] at (62,29.310){Frequency};
\draw[Teal,line width=.85pt,solid] (7,8.384)--(13,10.101)--(19,11.195)--(25,11.810)--(37,19.621)--(61,15.396);
\fill[Teal] (7,8.384) circle (.51mm);\fill[Teal] (13,10.101) circle (.51mm);\fill[Teal] (19,11.195) circle (.51mm);\fill[Teal] (25,11.810) circle (.51mm);\fill[Teal] (37,19.621) circle (.51mm);\fill[Teal] (61,15.396) circle (.51mm);
\node[anchor=west,text=Teal,font=\footnotesize\sffamily\bfseries] at (62,15.396){Direct};
\draw[Slate,line width=.85pt,dashed] (7,4.377)--(13,5.867)--(19,6.709)--(25,7.146)--(37,5.901)--(61,5.547);
\fill[Slate] (7,4.377) circle (.51mm);\fill[Slate] (13,5.867) circle (.51mm);\fill[Slate] (19,6.709) circle (.51mm);\fill[Slate] (25,7.146) circle (.51mm);\fill[Slate] (37,5.901) circle (.51mm);\fill[Slate] (61,5.547) circle (.51mm);
\node[anchor=west,text=Slate,font=\footnotesize\sffamily\bfseries] at (62,4.65){ImagineQ};
\draw[black,line width=.85pt,dotted] (7,5.177)--(13,6.641)--(19,7.980)--(25,7.946)--(37,7.904)--(61,8.434);
\fill[black] (7,5.177) circle (.51mm);\fill[black] (13,6.641) circle (.51mm);\fill[black] (19,7.980) circle (.51mm);\fill[black] (25,7.946) circle (.51mm);\fill[black] (37,7.904) circle (.51mm);\fill[black] (61,8.434) circle (.51mm);
\node[anchor=west,text=black,font=\footnotesize\sffamily\bfseries] at (62,9.25){ImagineTool};
\foreach \y/\lab in {0/0,7.5/0.5,15/1,22.5/1.5,30/2}{\draw[Slate!25] (89,\y)--(161,\y);\node[left] at (89,\y){\lab};}
\fill[Teal!80] (92,0) rectangle (98,0.00);
\node[above,font=\scriptsize\sffamily] at (95,0.00){0/104};
\node[below] at (95,0){1};
\fill[Teal!80] (104,0) rectangle (110,26.01);
\node[above,font=\scriptsize\sffamily] at (107,26.01){6/346};
\node[below] at (107,0){2};
\fill[Teal!80] (116,0) rectangle (122,25.64);
\node[above,font=\scriptsize\sffamily] at (119,25.64){8/468};
\node[below] at (119,0){3};
\fill[Teal!80] (128,0) rectangle (134,26.41);
\node[above,font=\scriptsize\sffamily] at (131,26.41){10/568};
\node[below] at (131,0){4};
\fill[Teal!80] (140,0) rectangle (146,7.03);
\node[above,font=\scriptsize\sffamily] at (143,7.03){4/854};
\node[below] at (143,0){6};
\fill[Teal!80] (152,0) rectangle (158,3.67);
\node[above,font=\scriptsize\sffamily] at (155,3.67){2/818};
\node[below] at (155,0){10};
\node at (34,-6.6){Acquisition budget $K$};
\node at (125,-6.6){Acquisition budget $K$};
\end{tikzpicture}
\caption{\textbf{Acquisition capacity and tool admission.} (A) Accuracy with fallback available over 11,880 decisions per policy and budget. Each question has equal weight. Lines connect the six tested budgets. (B) The bars show the percentage of proposals admitted at each budget. Labels report admissions and proposals. The planner ranks tools independently at each budget, so the selected sets need not be nested.}\label{fig:budget}
\end{figure}
The contrast between \textsc{ImagineQ} and \textsc{Direct} measures the effect of requesting explicit questions and links to tools. \textsc{ImagineQ} exceeded \textsc{Direct} in two comparisons, both with GPT-4.1. The estimated gains were 0.73 points on ScienceWorld and 0.50 on SimPhysQA, with both intervals including zero. The other ten favored direct selection. On CLEVRER, the advantage of direct selection ranged from 3.88 to 10.75 points across the three models. Equation~\eqref{eq:gain} provides one interpretation of this pattern. Several plausible questions can depend on the same operation. In that case a frequency ranking can select a useful tool even when the planner has little information about the eventual question. The accuracy comparison evaluates the resulting choices. Assessing how closely the imagined questions resembled the evaluation questions would require a separate measure of question similarity.
\paragraph{Dependence on the acquisition budget.}
The advantage of \textsc{Frequency} over \textsc{ImagineQ} persisted at every positive budget (Figure~\ref{fig:budget}A). From $K=1$ to $K=10$, accuracy increased from 43.40\% to 49.31\% for \textsc{Frequency} and from 24.38\% to 25.55\% for \textsc{ImagineQ}. Additional capacity also allowed a planner to revise its selection. For example, \textsc{Direct} attained 39.62\% at $K=6$ and 35.40\% at $K=10$. The comparison across budgets measures the performance of the resulting plans, including any change in which operations the planner prioritized.
\paragraph{Allocation of additional capacity.}
The two largest budgets accounted for 1,672 of 3,158 proposals and six of 30 admissions (Figure~\ref{fig:budget}B). The admission rate was 1.74\% at budgets two through four (24 of 1,382) and 0.36\% at budgets six and ten (6 of 1,672). At $K=1$ none of the 104 proposals passed. These rates describe how the mix of proposed computations and successful implementations varied across budgets. Reconstructing a fixed set of specifications allows us to compare implementations while controlling for the choice of computation.
\subsection{Acquisition controls and the effect of conditioning on response validity}
Table~\ref{tab:grid} presents two evaluations of each policy. The first retains the zero-budget control and scores all outcomes. The second restricts the positive budgets to decisions on which every policy returned a valid format. In both analyses \textsc{Frequency} ranks first among the original policies in each model--environment pair. The second analysis describes a selected population whose size depends on the model. For example, the Llama comparison retains 60 of the 4,800 CLEVRER decisions. Appendix~\ref{app:format} gives a complementary analysis that preserves the original denominator.
\begin{table}[!ht]\centering\small
\caption{Accuracy (\%) with fallback allowed. F, D, Q, and T follow Table~\ref{tab:policy}. Each model has 28 evaluations per question and policy across all budgets. The right block reports the number $n$ of surviving paired evaluations out of 24 per question, followed by accuracy on those pairs.}\label{tab:grid}
\begin{tabular*}{\linewidth}{@{\extracolsep{\fill}}llrrrrrrrrr@{}}\toprule
& &\multicolumn{4}{c}{All budgets, all outcomes}&\multicolumn{5}{c}{Positive budgets, all four format-valid}\\\cmidrule(lr){3-6}\cmidrule(l){7-11}
Model&Environment&F&D&Q&T&$n$&F&D&Q&T\\\midrule
GPT-4.1&Plancraft&49.96&37.95&36.84&36.54&11,886&52.39&38.40&37.11&36.80\\
&ScienceWorld&41.27&32.51&33.14&35.11&4,640&43.53&33.32&34.18&36.29\\
&CLEVRER&41.14&26.55&23.23&23.23&4,756&44.37&27.33&23.44&23.34\\
&SimPhysQA&52.00&50.43&50.86&49.79&2,388&55.61&53.77&54.27&53.02\\\addlinespace
GPT-4.1 mini&Plancraft&46.90&38.60&35.15&35.27&11,412&48.95&38.95&36.90&35.38\\
&ScienceWorld&43.70&36.67&33.49&34.41&4,376&45.61&37.36&36.27&35.35\\
&CLEVRER&46.21&30.14&23.73&25.91&4,288&50.54&30.36&26.38&26.70\\
&SimPhysQA&52.00&47.71&45.57&44.93&2,320&54.66&49.57&48.10&47.59\\\addlinespace
Llama 3.3 70B&Plancraft&41.88&26.66&13.95&17.02&1,153&46.31&37.38&36.34&36.69\\
&ScienceWorld&31.48&20.08&6.85&14.10&244&31.56&22.95&22.95&28.69\\
&CLEVRER&41.46&15.23&6.02&5.46&60&45.00&21.67&23.33&21.67\\
&SimPhysQA&52.00&32.00&14.14&14.14&84&57.14&57.14&57.14&54.76\\\bottomrule
\end{tabular*}
\end{table}
\begin{table}[!ht]\centering\small
\caption{Correct responses by acquisition budget with fallback allowed. Each policy has 11,880 evaluations per row. Proposal counts belong only to the construction policy. The same evaluation questions recur across rows.}\label{tab:bybudget}
\begin{tabular*}{\linewidth}{@{\extracolsep{\fill}}rrrrrrrr@{}}\toprule
$K$ & Frequency & Direct & ImagineQ & ImagineTool & Proposed & Admitted & Direct uses\\\midrule
0&3,510&3,510&3,510&3,492&0&0&0\\
1&5,156&3,372&2,896&2,991&104&0&0\\
2&5,530&3,576&3,073&3,165&346&6&2\\
3&5,702&3,706&3,173&3,324&468&8&0\\
4&5,662&3,779&3,225&3,320&568&10&2\\
6&5,758&4,707&3,077&3,315&854&4&0\\
10&5,858&4,205&3,035&3,378&818&2&0\\\bottomrule
\end{tabular*}\end{table}
Table~\ref{tab:bybudget} provides two checks on attribution. At $K=0$, every policy has the same tools, yet the separate construction run yielded 18 fewer correct responses. At $K=1$, the planner proposed 104 tools and installed none. The construction policy nevertheless yielded 95 more correct responses than question imagination alone. Both contrasts can occur in the absence of any direct answer from a new program. We therefore condition the replay on a recorded plan and preserve each original outcome unless an admitted replacement supplies the answer.
\endgroup
\renewcommand{\arraystretch}{0.91}
\setlength{\intextsep}{6pt plus 1pt minus 1pt}
\setlength{\textfloatsep}{7pt plus 1pt minus 1pt}
\setlength{\abovedisplayskip}{4pt}
\setlength{\belowdisplayskip}{4pt}
\captionsetup{skip=3pt}

\section{Attribution of policy differences to response format and direct use}\label{app:format}
\subsection{A decomposition on the original evaluation population}
We orient each contrast from the second policy named in Table~\ref{tab:format} to the first. A gain changes an incorrect answer, an abstention, or a format failure into a correct answer. A loss changes a correct answer into any of those outcomes. Let $G_v$ and $L_v$ count gains and losses among pairs with two valid formats. Let $F_C$ count changes from a format failure to a correct answer and $C_F$ the reverse. All other pairs involving a format failure have zero change in correctness. The accuracy difference $\Delta$ over $n$ pairs therefore satisfies
\begin{equation}\label{eq:format}
 n\Delta=(G_v-L_v)+(F_C-C_F).
\end{equation}
Equation~\eqref{eq:format} uses the original denominator for both terms. A valid response can still contain a wrong answer or an abstention. Consequently, the decomposition requires no assumptions about which answer the agent might have returned had its response met the format requirement. We pool the six positive budgets across environments and instruction conditions within each model.
\begin{table}[!ht]\centering\small
\caption{Exact paired counts with fallback allowed. Each row has $n=23{,}760$ evaluations. The column headed \emph{Both valid} counts pairs with two valid formats. The final columns give the contributions from pairs with two valid formats and pairs with a format failure, followed by their sum. Q, D and T follow Table~\ref{tab:policy}.}\label{tab:format}
\begin{tabular*}{\linewidth}{@{\extracolsep{\fill}}llrrrrrrrr@{}}\toprule
Model & Contrast & Both valid & $G_v$ & $L_v$ & $F_C$ & $C_F$ & $G_v-L_v$ & $F_C-C_F$ & Net\\\midrule
GPT-4.1 &Q$-$D&23,694&451&737&8&16&$-286$&$-8$&$-294$\\
GPT-4.1 mini &Q$-$D&22,468&484&969&0&587&$-485$&$-587$&$-1,072$\\
Llama &Q$-$D&3,949&62&89&530&4,003&$-27$&$-3,473$&$-3,500$\\\midrule
GPT-4.1 &T$-$Q&23,694&608&583&16&3&25&13&38\\
GPT-4.1 mini &T$-$Q&22,396&585&797&437&52&$-212$&385&173\\
Llama &T$-$Q&2,073&99&78&2,013&1,231&21&782&803\\\bottomrule
\end{tabular*}\end{table}
Restricting evaluation to decisions with four valid formats preserved the lead of \textsc{Frequency} in all twelve comparisons (Table~\ref{tab:grid}). The extent to which this subset represents the original population varies by model. On CLEVRER, GPT-4.1 retained 4,756 of 4,800 decisions. Direct selection led question imagination by 3.89 points on these decisions and 3.88 points overall. For Llama the two policies tied on the 60 retained decisions. The restriction excluded the other 4,740, limiting the scope of that comparison. For example, GPT-4.1 mini records a net loss of $797-585=212$ correct answers on pairs with two valid formats when we permit construction. Changes involving format failures contribute $437-52=385$, giving a net increase of 173. This planner proposed no new tools. The decomposition identifies the source of a positive policy difference even in the absence of any opportunity for direct use.

\subsection{Linking imagined questions to executed programs}
\begin{figure}[!ht]
\centering
\begin{tikzpicture}[x=1mm,y=.85mm,font=\small\sffamily]
\fill[Crimson!5,rounded corners=2pt] (0,20) rectangle (168,37);
\fill[Teal!6,rounded corners=2pt] (0,1) rectangle (168,18);
\foreach \x/\l in {2/Imagined question,53/Executable test,113/Validation,140/Direct use}{\node[anchor=west,font=\small\bfseries\sffamily,text=Ink] at (\x,41){\l};}
\foreach \y/\c in {28.5/Crimson,9.5/Teal}{\foreach \x in {48,108,135}{\draw[-{Stealth[length=1.55mm]},\c,line width=.7pt] (\x,\y)--(\x+4,\y);}}
\node[anchor=west,align=left] at (2,28.5){\textcolor{Crimson}{\textbf{Plancraft}}\\How will smelting change\\slots I31 and I4?};
\node[anchor=west,align=left] at (53,28.5){Check source and destination\\quantities and preserve the\\remaining inventory.};
\node[anchor=west,align=left] at (113,28.5){\textbf{3 of 209}\\answered\\3 correct};
\node[anchor=west,align=left] at (140,28.5){\textbf{1 question}\\2 settings\\2 correct};
\node[anchor=west,align=left] at (2,9.5){\textcolor{Teal}{\textbf{ScienceWorld}}\\Which greenhouse doors\\are open or closed?};
\node[anchor=west,align=left] at (53,9.5){Check the room description\\for an open hallway door and\\a closed outside door.};
\node[anchor=west,align=left] at (113,9.5){\textbf{3 of 146}\\answered\\3 correct};
\node[anchor=west,align=left] at (140,9.5){\textbf{1 question}\\2 settings\\2 correct};
\end{tikzpicture}
\caption{\textbf{Direct uses in the original policy comparison.} We paraphrase the imagined questions and summarize the computations on the evaluation inputs. Both tools reached the minimum support of three correct answers per validation check. The validation denominator includes all eligible examples, some of which concern other operations. Two instruction settings repeat each evaluation question.}\label{fig:trace}
\end{figure}
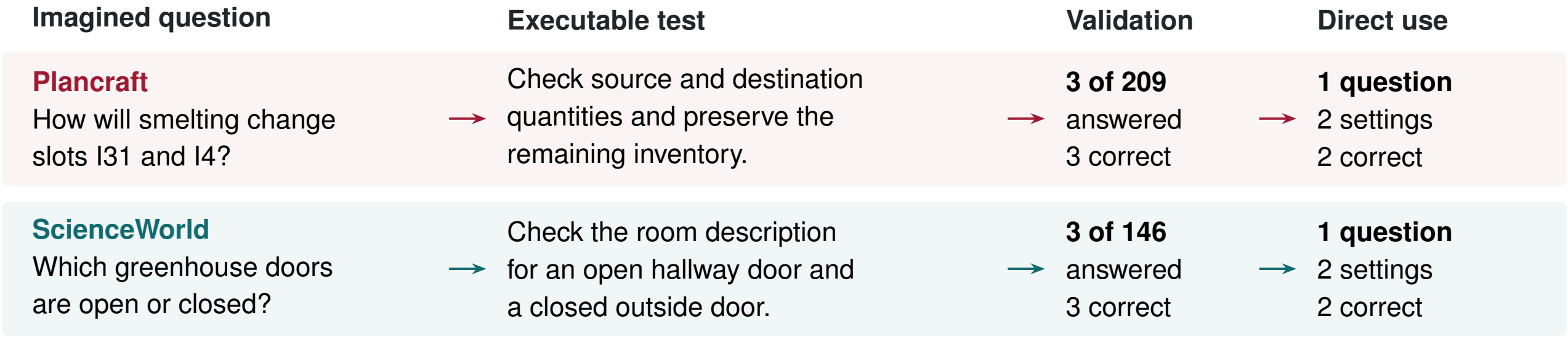

We associate each admitted program with its source case, planner, instruction condition, and budget. We then identify the operation that supplied the final answer and compare its correctness with \textsc{ImagineQ} under each fallback condition. Question indices start at zero within each environment. The two cases in Figure~\ref{fig:trace} account for all four direct uses in the original experiment.
\paragraph{Plancraft, question index 385.} On trajectory \texttt{TEST0452}, step 9, GPT-4.1 proposed \texttt{inventory\_after\_smelt} at $K=4$. The program checked changes in slots I31 and I4 and preservation of other inventory entries. Each of the two versions answered 7 of 195 probe examples and 3 of 209 validation examples without error. The public program identifiers are 49 and 62. Both selected the correct evaluation inventory.

\paragraph{ScienceWorld, question index 27.} On test case 152, GPT-4.1 proposed \texttt{door\_state\_extractor} at $K=2$. The program matched an open hallway door and a closed outside door to a candidate description. It answered 12 of 300 probe examples and 3 of 146 validation examples without error. Both records have program identifier 127. The instruction conditions in both environments were baseline and answering guidance alone. Thus four uses represent two underlying questions and three distinct source strings.

\paragraph{Analysis release.} The \href{https://github.com/kauroy1994/imagine-tools}{public repository} provides the original policy scores and per-attempt counts. Running \texttt{python reproduce.py} with Python 3.10 or later regenerates the accuracy, paired, revision, proposal and setting tables. The budget totals sum setting counts. To reproduce Table~\ref{tab:format}, align the four outcome strings in each positive-budget, fallback-allowed record by question index and count the transitions in Equation~\eqref{eq:format}. The release supports analysis of recorded outcomes. It omits private trajectories, generated source code and raw model replies, which a fresh execution or independent semantic audit would require.

\subsection{Paired policy outcomes conditional on rejection}
\begin{table}[!ht]
\caption{\textbf{Paired outcomes after rejection.} We retain configurations where both policies produced format-valid outcomes. Loss and gain count correct answers lost and gained by \textsc{ImagineTool} relative to \textsc{ImagineQ}. Differences are percentage points with pointwise 95\% intervals.}\label{tab:loss}
\centering\small\setlength{\tabcolsep}{2pt}
\begin{tabular*}{\linewidth}{@{\extracolsep{\fill}}llrrr r@{}}\toprule
Model&Fallback&Pairs&Loss&Gain& Difference [interval]\\\midrule
GPT-4.1&Allow&938&34&17&$-1.81\ [-3.96,0.21]$\\
&Withhold&938&22&0&$-2.35\ [-4.65,-0.43]$\\
Llama&Allow&418&30&25&$-1.20\ [-5.56,2.97]$\\
&Withhold&418&16&0&$-3.83\ [-6.03,-1.85]$\\\bottomrule
\end{tabular*}
\end{table}
Table~\ref{tab:loss} covers plans with a rejected proposal and two valid responses. With fallback withheld, the construction policy lost 38 correct responses and gained none. SimPhysQA contributed 36 losses. The 22 losses under GPT-4.1 came from four source groups and the 16 under Llama from six. The policy that proposes a new operation also determines which decisions enter this subset. These conditional differences describe the selected cases. Estimating the value of the next available catalog operation would require installing it in the same vacant position.

\paragraph{Contribution of decisions outside direct use.}
On ScienceWorld, GPT-4.1 improved from 1,588 to 1,691 correct answers in 4,656 evaluations. Even if the comparison agent had missed both direct uses, they could account for at most $100(2/4656)=0.043$ percentage points of the observed 2.21-point gain. In fact, both were ties. The other pairs produced all 103 net gains. Wrong answers also increased, from 1,462 to 1,723. Accuracy conditional on a correct or wrong response fell from 52.1\% to 49.5\%. With fallback withheld the difference narrowed to 338 versus 332 correct responses. GPT-4.1 mini provides a second check. On CLEVRER the policy that allowed construction gained 2.54 points despite proposing no programs. Of 122 net additional correct answers, 14 came from pairs with two valid formats. The remaining 108 came from differences involving format failures. In both examples the measured advantage of the policy exceeds what the programs themselves could have supplied directly.

\section{Controlled reconstruction of imagined tools}\label{app:replay}
\subsection{Matched requests and constructor-specific revision histories}
We identify every position in the recorded \textsc{ImagineTool} plans that the planner reserved for a proposed computation. For each position we reconstruct the original request from its specification, linked question, public observation, interface, and ordered development examples. We verify the message digest against the initial construction request. The evaluation question, its alternatives, and its reference answer remain hidden from both constructors. We preserve the development partition, program interface, execution restrictions, and admission criterion in Appendices~\ref{app:prompt} and~\ref{app:counts}. We assign each request to \texttt{qwen/qwen3.6-27b} and \texttt{openai/gpt-5.3-codex} at temperature zero. Both constructors receive 8,192 output tokens per attempt. We stop at the first admission under Equation~\eqref{eq:admit} or after three attempts. The two constructors receive identical initial messages. Subsequent messages contain the constructor's own program and feedback, so the contrast measures the two procedures over their full revision histories. The original proposing model had an allowance of 2,400 tokens. Comparisons with that model consequently include the change in allowance as well as the change in constructor.

\subsection{Recovery per reserved position and per distinct request}
Each reservation contributes one proposal occurrence. When two budgets include the same high-ranked operation, they can produce identical requests. We group requests by environment, initial message digest, and development matching signature. Each constructor processes each group once. We assign its result to every occurrence in the corresponding plan. The 3,128 rejected occurrences represent 1,356 distinct requests. The 30 previously admitted occurrences represent 12 further requests. We reconstruct the latter as positive controls and retain their original implementations in replay.
\begin{table}[!ht]
\caption{\textbf{Reconstruction of identical requests.} Both and Neither count paired outcomes. The last column reports the difference in recovery rates between Codex and Qwen in percentage points. The positive controls test whether a fresh implementation can pass the same check as a previously admitted tool.}\label{tab:pairedrec}
\centering\small
\begin{tabular*}{\linewidth}{@{\extracolsep{\fill}}lrrrrrr@{}}\toprule
Population & Total & Qwen & Codex & Both & Neither & Difference [95\% interval]\\\midrule
Rejected occurrences &3,128&106&1,412&88&1,698&$41.75\ [39.47,44.04]$\\
Distinct requests &1,356&47&667&38&680&$45.72\ [43.45,48.01]$\\\midrule
Control occurrences &30&8&28&8&2&---\\
Distinct controls &12&3&11&3&1&---\\\bottomrule
\end{tabular*}\end{table}
Table~\ref{tab:pairedrec} supports two paired estimates. For occurrences, $1{,}412-88=1{,}324$ passed only with Codex and $106-88=18$ only with Qwen. Dividing the difference by 3,128 yields a 41.75 percentage point advantage. For distinct requests, the corresponding counts are 629 and nine, giving $100(629-9)/1{,}356=45.72$ points. The former weights a request by how often a planner allocated a position to it. The latter weights each request once. Among the 12 distinct controls, Codex reproduced admission in 11 cases and Qwen in three. This comparison concerns a small population selected for prior success.
\begin{table}[!ht]
\caption{\textbf{Recovery by original proposer and task.} Each block gives the counts for the two constructors. The total in each block counts rejected proposals from that planner. GPT-4.1 mini produced no proposals.}\label{tab:proposer}
\centering\small
\begin{tabular*}{\linewidth}{@{\extracolsep{\fill}}lrrrrrr@{}}\toprule
&\multicolumn{3}{c}{GPT-4.1 proposals}&\multicolumn{3}{c}{Llama 3.3 70B proposals}\\\cmidrule(lr){2-4}\cmidrule(l){5-7}
Environment & Total & Qwen & Codex & Total & Qwen & Codex\\\midrule
Plancraft&220&6&156&1,136&56&994\\
ScienceWorld&356&8&32&616&12&98\\
CLEVRER&276&0&0&216&0&0\\
SimPhysQA&120&16&40&188&8&92\\\midrule
Total&972&30&228&2,156&76&1,184\\\bottomrule
\end{tabular*}\end{table}
The composition of the rejected set varies across planners (Table~\ref{tab:proposer}). Plancraft accounts for 1,136 of the 2,156 Llama proposals and 220 of the 972 GPT-4.1 proposals. Within Plancraft, Codex recovered 994 and 156 proposals, respectively. Comparing the planners' pooled recovery rates therefore combines differences in environment composition with differences among proposed computations within an environment. The paired comparison in Table~\ref{tab:pairedrec} assigns both constructors the same proposals.

\paragraph{Revision by the original constructor.}
\begin{table}[!ht]
\caption{\textbf{Revision outcomes.} Rows group proposals by the first failed attempt. Columns give final outcomes after up to two revisions. Low denotes insufficient support, W a wrong prediction without execution failure, E an execution failure, and Pass admission.}\label{tab:retry}
\centering\small
\begin{tabular*}{\linewidth}{@{\extracolsep{\fill}}llrrrrr@{}}\toprule
Model&Initial&Low&W&E&Pass&Total\\\midrule
GPT-4.1&Low&608&12&2&0&622\\
&W&54&190&12&2&258\\
&E&38&50&6&4&98\\\midrule
Llama&Low&398&102&44&0&544\\
&W&22&126&4&0&152\\
&E&625&440&395&4&1,464\\\bottomrule
\end{tabular*}
\end{table}
Twenty proposals passed on the first attempt, six on the second, and four on the third. Among the 3,138 initial failures in Table~\ref{tab:retry}, 1,562 involved an execution failure. Revision eliminated the execution failure in 1,161 cases. Eight of these passed validation, 663 lacked support, and 490 made incorrect predictions. Successful execution thus represented a substantial intermediate improvement whose predictive value depended on the program's subsequent behavior. For the 1,166 proposals that initially lacked support, revision by the original constructor led to insufficient support in 1,006 cases and incorrect predictions or execution failures in 160. Reconstructing those same specifications yielded 506 admissions with Codex and 42 with Qwen. The fixed examples therefore provided sufficient evidence for many of the proposed computations once a different constructor implemented them.
\subsection{Recovery conditional on the initial and final program outcomes}
We distinguish the first unsuccessful implementation of a specification from the implementation remaining after revision. Table~\ref{tab:recoveryreason} classifies the latter by the stage at which it stopped and the reason for rejection. Any program reaching validation has already passed the probe. A program that produces both an execution error and an incorrect prediction enters the execution category. The final two columns track whether the executor selected a Codex implementation and whether the resulting answer matched the reference.
\begin{table}[!ht]
\caption{\textbf{Recovery and use by original outcome.} The first two recovery columns refer to the same set of proposals. The last two columns count Codex responses selected by the executor and the subset that were correct.}\label{tab:recoveryreason}
\centering\small
\begin{tabular*}{\linewidth}{@{\extracolsep{\fill}}lrrrrr@{}}\toprule
Original outcome&Rejected&Qwen recovered&Codex recovered&Codex used&Correct uses\\\midrule
No validation answers&1,730&63&732&226&223\\
Incorrect probe answer&903&30&523&160&160\\
Probe execution or output error&399&5&124&31&30\\
Program did not load&52&7&22&6&6\\
Incorrect validation answer&17&1&3&3&3\\
One or two valid answers only&15&0&4&4&4\\
Validation execution or output error&12&0&4&4&4\\\midrule
Total&3,128&106&1,412&432&428\\\bottomrule
\end{tabular*}\end{table}

\paragraph{Revision trajectories.} Among proposals whose first implementation failed solely for insufficient support, 608 of 622 GPT-4.1 proposals and 398 of 544 Llama proposals retained that outcome. For Llama, another 102 ended with an incorrect prediction and 44 with an execution failure. No proposal in this initial category passed under the original constructor. The 1,166 first-attempt cases therefore measure the outcome of revision from a common starting condition, whereas the 1,745 final low-support cases in Table~\ref{tab:reject} include programs that initially failed for other reasons. The new constructors also benefited from the additional opportunities to submit an implementation. Qwen first passed on attempts one, two, and three for 32, 40, and 34 occurrences, respectively. Codex first passed for 560, 544, and 308. The second and third attempts together supplied 40 of the 54 Qwen answers and 192 of the 432 Codex answers. Isolating the contribution of the feedback content would require a comparison against repeated attempts without feedback.

\subsection{Applicability across CLEVRER question types}
We separately evaluated the last implementation of each of the 123 distinct CLEVRER requests per constructor on all 217 validation questions. The set comprises 154 descriptive, 27 counterfactual, 23 explanatory, and 13 predictive questions. Including programs that stopped at the probe allows us to examine whether implementations that respond more often also meet the accuracy criterion. We retained the original admission decisions throughout this analysis.
\begin{table}[!ht]
\caption{\textbf{Behavior of final CLEVRER implementations.} Silent programs run successfully and abstain on every validation question. Responding programs give at least one answer of the required type. The last column counts responding programs with at least one wrong answer. Programs can also fail to load or encounter execution errors.}\label{tab:clevsupport}
\centering\small
\begin{tabular*}{\linewidth}{@{\extracolsep{\fill}}llrrrr@{}}\toprule
Constructor & Population & Programs & Silent & Responding & Any wrong answer\\\midrule
Qwen & All final implementations&123&77&42&42\\
& Passed the probe&77&77&0&0\\
Codex & All final implementations&123&98&22&21\\
& Passed the probe&100&98&2&2\\\bottomrule
\end{tabular*}\end{table}
Of the 42 Qwen implementations that returned at least one answer, all made an error. Among the 22 responding Codex implementations, 21 made an error (Table~\ref{tab:clevsupport}). Restricting the analysis to programs that passed the probe leaves no responding Qwen programs and two responding Codex programs. Together the latter supplied two correct and two incorrect answers. These counts locate the reduction in coverage relative to the probe and preserve the distinction between observed response frequency and the set of inputs for which a rule was intended.

\section{Downstream contribution of reconstructed tools}\label{app:impact}
\subsection{Paired replay and assignment of final answers}
We match each question to its environment, source group, planner, instruction condition, and budget in the original \textsc{ImagineTool} plan. We verify the proposal identifiers and available positions, then recompute the original scores from the traces. All $2\times83{,}160=166{,}320$ scores agree with the recorded outcomes. We use archived scores for \textsc{ImagineQ}. The remaining two conditions replace rejected proposals with admitted Qwen or Codex programs while leaving every original admission unchanged. We execute each distinct program and evaluation input once within the isolated environment, including the original admitted programs. This yields 769 distinct program--input pairs. Each program sees only the inputs permitted in Table~\ref{tab:contract}. We apply the execution order in Appendix~\ref{app:data} to the recorded outputs. The first eligible answer takes precedence even if a later program would answer correctly. Only the evaluator consults the reference. A second traversal in reverse order that retained the earliest eligible answer reproduced all four conditions under both fallback rules.
\begin{table}[!ht]
\caption{\textbf{Paired QA outcomes on the full grid.} Each row covers 83,160 decisions. Accuracy counts correct answers over all decisions. Coverage counts any scored answer over all decisions. Precision counts correct answers among those answered. The last column gives the change in accuracy relative to the original \textsc{ImagineTool} plan in percentage points.}\label{tab:replayall}
\centering\small
\begin{tabular*}{\linewidth}{@{\extracolsep{\fill}}llrrrrr@{}}\toprule
Fallback & Policy or replay & Correct & Accuracy (\%) & Coverage (\%) & Precision (\%) & Change [95\% interval]\\\midrule
Allowed &\textsc{ImagineQ}&21,989&26.44&48.92&54.05&---\\
&\textsc{ImagineTool}&22,985&27.64&51.49&53.67&Reference\\
&Qwen replay&23,021&27.68&51.51&53.74&$0.043\ [0.024,0.065]$\\
&Codex replay&23,303&28.02&51.69&54.21&$0.382\ [0.302,0.470]$\\\midrule
Withheld &\textsc{ImagineQ}&8,832&10.62&12.53&84.73&---\\
&\textsc{ImagineTool}&8,952&10.76&12.08&89.09&Reference\\
&Qwen replay&9,006&10.83&12.15&89.15&$0.065\ [0.039,0.095]$\\
&Codex replay&9,380&11.28&12.60&89.50&$0.515\ [0.421,0.615]$\\\bottomrule
\end{tabular*}\end{table}
Table~\ref{tab:replayall} includes the zero-budget control. Both replays preserve the original answer for every decision with no rejected proposal, including every zero-budget decision. Across the 71,280 positive-budget decisions, Codex raises the count of correct answers from 19,493 to 19,811 with fallback allowed. Across the 48,163 positive-budget decisions for which both original policies produced valid formats, the corresponding counts are 17,027 and 17,155. The latter restriction selects on policy behavior. It measures performance on that common subset.

\subsection{Relationship between conditional and population accuracy}
Let $R$ be the set of decisions with at least one rejected proposal. Multiple rejected proposals within a decision create several opportunities for recovery but only one opportunity to change the final answer. Since $d_i=0$ outside $R$ in controlled replay, the change in accuracy factors as
\begin{equation}\label{eq:exposure}
\Delta_{\mathrm{replay}}=\frac{|R|}{n}\left(\frac{1}{|R|}\sum_{i\in R}d_i\right),\qquad |R|>0.
\end{equation}
Of 83,160 decisions, 2,926 contain the 3,128 rejected proposals. Equation~\eqref{eq:exposure} gives $100(2{,}926/83{,}160)(318/2{,}926)=0.382$ percentage points for Codex with fallback available. On the 2,926 decisions alone, Qwen gains 1.23 points [0.68, 1.85] and Codex gains 10.87 [8.73, 13.08]. With fallback withheld, the corresponding gains are 1.85 [1.09, 2.71] and 14.63 [12.14, 17.15]. Comparing Codex directly with Qwen across all decisions with fallback available yields 288 gains and six losses, or 0.339 points [0.263, 0.421]. With fallback withheld, 388 gains and 14 losses yield 0.450 points [0.360, 0.545].

\subsection{Response substitutions and distinct questions}
Table~\ref{tab:substitution} partitions direct uses by the correctness of the original and replacement answers. A fallback can itself abstain. Of the 164 abstentions resolved by Codex, 70 followed a fallback attempt and 94 arose elsewhere. With fallback withheld, every direct use replaces an abstention. All 54 Qwen answers and 428 of the 432 Codex answers match the reference.
\begin{table}[!ht]
\caption{\textbf{Direct uses by original response with fallback allowed.} The first four outcome columns partition all uses. The final column separately counts cases in which a recovered tool took the place of a fallback operation.}\label{tab:substitution}
\centering\small
\begin{tabular*}{\linewidth}{@{\extracolsep{\fill}}lrrrrrr@{}}\toprule
&\multicolumn{3}{c}{Correct after replay}&\multicolumn{1}{c}{Wrong after replay}&&\\\cmidrule(lr){2-4}\cmidrule(lr){5-5}
Constructor & Prior abstention & Prior error & Prior correct & Prior error & Total uses & Replaced fallback\\\midrule
Qwen&12&24&18&0&54&44\\
Codex&164&154&110&4&432&338\\\bottomrule
\end{tabular*}\end{table}

\paragraph{Coverage across configurations.} The same question may benefit in one configuration and already have a correct answer in another. With fallback available, Codex improved at least one decision on 98 of the 990 questions and Qwen on 18. We next restrict attention to questions that the original plan answered correctly in no configuration. Codex supplied a first correct answer for 40 such questions, 37 in Plancraft and three in ScienceWorld. The number with at least one correct answer rose from 595 to 635 for Codex and to 605 for Qwen. With fallback withheld, the corresponding counts were 163 originally, 277 for Codex, and 184 for Qwen. This measure describes the union of successes across configurations. It does not imply that an agent could select the successful configuration in advance.

\paragraph{Sensitivity to hosted inference.} A program that abstains may still change the evidence available to a hosted predictor. Our primary analysis retains the recorded prediction. We identified 434 decisions for Codex and 18 for Qwen on which this evidence could change. Holding the other decisions fixed, we scored every potentially affected decision as incorrect to obtain a lower bound and as correct to obtain an upper bound. The resulting gains range from 189 to 623 correct decisions for Codex and 29 to 47 for Qwen. These bounds concern the response to changed evidence. The bootstrap intervals instead measure sampling variation across source groups.

\paragraph{Resampling for reconstruction and replay.} We draw source groups within each environment and retain all occurrences of a request with their paired outcomes. Each distinct request belongs to one source group. For these comparisons we compute Equation~\eqref{eq:boot} within each environment and combine the results using the observed environment shares for the relevant unit of analysis. We report the 2.5th and 97.5th percentiles of 10,000 replicates with seed 20261226. These intervals condition on the requests and responses observed in the four study populations.

\paragraph{Further tests of the proposed computation.} The reconstruction experiment preserves the association between a scenario, an imagined question, and a proposed computation. Its results establish that implementable specifications occur among rejected proposals. A complementary test would vary the association itself. Exchanging imagined questions between scenarios of the same task type while matching their number and length would allow us to measure how much selection depends on the information specific to the observed scenario.

\paragraph{Allocation of inference resources.} A fixed inference budget motivated the choice of planners for the full acquisition experiment. Reusing their proposals allowed us to concentrate additional inference on implementation. Table~\ref{tab:costs} separates calibration from reconstruction at 8,192 tokens, including positive controls. Dividing the confirmed reconstruction charges by the number of distinct rejected requests recovered gives \$0.98 for Qwen and \$0.17 for Codex. These averages include early stopping and the reuse of identical requests. Equal token allowances produced different numbers of responses that reached the limit.
\begin{table}[!ht]
\caption{\textbf{Recorded model usage for reconstruction.} Charges in US dollars include confirmed responses only. Eight additional requests have uncertain billing, with \$2.04 reserved in total. The downstream replay used no additional model calls.}\label{tab:costs}
\centering\small
\begin{tabular*}{\linewidth}{@{\extracolsep{\fill}}llrrrrr@{}}\toprule
Phase&Constructor&Responses&Input tokens&Output tokens&Length stops&Charge (USD)\\\midrule
Calibration&Qwen&297&2,188,054&564,845&107&2.51\\
&Codex&274&1,570,427&502,776&89&8.45\\
Reconstruction&Qwen&4,055&35,852,089&11,028,332&173&45.91\\
&Codex&3,305&19,872,571&6,681,828&0&112.76\\\bottomrule
\end{tabular*}\end{table}

\subsection{Reproducing the direct contribution of an imagined tool}\label{app:audit}
The replay uses the original execution order to distinguish a program's ability to answer from its influence on the recorded decision. Algorithm~\ref{alg:replay} specifies this comparison for one constructor. We repeat the procedure independently for the other constructor. Each pass considers the same proposals. The executor never selects an answer on the basis of its correctness.
\begin{contributionsbox}
\refstepcounter{algorithm}\label{alg:replay}
\noindent\textbf{\textcolor{Crimson}{Algorithm~\thealgorithm.} Paired replay of reconstructed tools}
\begin{algorithmic}[1]
\setlength{\itemsep}{0pt}\setlength{\parsep}{0pt}
\Require Original plans, execution traces, recorded responses under both fallback conditions, reconstructed programs
\For{each recorded acquisition decision $i$}
  \State Retain the original catalog tools, admitted programs, and execution priorities.
  \For{each position reserved for a rejected specification in decision $i$}
    \State Match the implementation to the original request and its development partition.
    \If{the implementation satisfies Equation~\eqref{eq:admit}}
       \State Restore the program to that position and evaluate it on the permitted inputs in Table~\ref{tab:contract}.
       \State Record whether it returns a response of the required type, independently of its priority.
    \EndIf
  \EndFor
  \For{each fallback condition $b\in\{0,1\}$}
    \State Identify the first eligible answer under the execution order in Appendix~\ref{app:data}.
    \If{a recovered program supplies that answer}
       \State Score its prediction against the reference and record the program responsible for the answer.
    \Else
       \State Retain the original response and score for $(i,b)$, including abstentions and format failures.
    \EndIf
    \State Record the new score minus the original score once for $(i,b)$.
  \EndFor
\EndFor
\end{algorithmic}
\end{contributionsbox}

\paragraph{Consistency checks.} For Codex, $682-232-18=432$ applicable responses remain after accounting for questions that earlier operations had resolved. The four outcome categories in Table~\ref{tab:substitution} sum to $164+154+110+4=432$. Among these responses, $164+154+110=428$ are correct. Subtracting the 110 previously correct responses gives the same net gain as subtracting the two totals in Table~\ref{tab:replayall}, $23{,}303-22{,}985=318$. For Qwen, all 54 selected answers are correct and 18 replace earlier correct predictions, yielding $54-18=36$ additional correct answers. These equalities connect the counts of programs to the change in accuracy without counting repeated proposals as separate changes to the same answer.
\section{Recurring operations and answer quality}\label{app:diagnostics}
\subsection{Which questions require the same computation?}
We group evaluation questions by the set of task operations identified by the development mapping in Appendix~\ref{app:data}. We omit generic fallback and exact development lookup from this definition. We use the revealed target only to score the selected toolset. Two questions share a set when they require the same operations, even if their target values differ. Table~\ref{tab:demdiag} reports the prevalence of the largest set and the fraction of positive-budget decisions for which the agent has all of the required operations. An invalid plan counts as incomplete.
\begin{table}[!ht]\centering\small
\caption{\textbf{Demand and availability of operations.} Modal gives the percentage of questions in the largest set. Complete gives the percentage with all required operations. Access measures whether the dedicated fallback is available. Strict reports accuracy without fallback. F, D and Q denote \textsc{Frequency}, \textsc{Direct} and \textsc{ImagineQ}.}\label{tab:demdiag}
\begin{tabular*}{\linewidth}{@{\extracolsep{\fill}}lrrrrrrrrrrr@{}}\toprule
& & &\multicolumn{3}{c}{Complete}&\multicolumn{3}{c}{Access}&\multicolumn{3}{c}{Strict}\\\cmidrule(lr){4-6}\cmidrule(lr){7-9}\cmidrule(l){10-12}
Environment&Sets&Modal&F&D&Q&F&D&Q&F&D&Q\\\midrule
Plancraft&3&65.32&79.60&59.83&42.53&100&57.48&43.91&17.81&16.39&13.66\\
ScienceWorld&8&34.02&83.08&81.82&63.24&95.79&58.53&44.27&5.76&6.39&5.03\\
CLEVRER&3&56.50&71.67&49.81&33.90&100&48.92&31.97&0&0&0\\
SimPhysQA&6&33.00&89.33&66.22&50.53&89.67&74.72&57.67&51.50&38.08&30.50\\\bottomrule
\end{tabular*}\end{table}
The comparison separates three explanations for high accuracy. In SimPhysQA, the frequency ranking often completes a sequence of physical operations that support a prediction. In CLEVRER, the catalog provides computations on the observed segment but no catalog rule resolves an evaluation question. Access to hosted inference therefore determines whether a catalog policy can answer. In ScienceWorld, \textsc{Direct} achieves slightly higher strict accuracy than \textsc{Frequency} even though the latter has greater fallback access. Recurrence alone cannot explain the ordering under both execution rules.

\subsection{Answer quality and willingness to answer}
Let $n$ count all decisions, $c$ correct answers, $w$ incorrect answers, $a$ abstentions and $j$ format failures. Then $n=c+w+a+j$. We compute precision $c/(c+w)$, recall $c/n$, coverage $(c+w)/n$, selective risk $w/(c+w)$ and $F_1=2c/(n+c+w)$. Precision and selective risk are undefined if no answer is supplied. Because every question has a reference, recall equals accuracy. Table~\ref{tab:reliable} reports percentages. The same decisions appear in both panels. We retain recorded format failures under strict scoring. A changed hosted response might shift a strict outcome between a format failure and an abstention, but neither receives credit.
\begin{table}[!ht]\centering\small
\caption{\textbf{Answer quality over positive budgets.} Each row represents 71,280 decisions. The first four rows per panel are original policies. The last three use the frequency ranking and at most one validated program. Frozen responses apply to hybrid rows with fallback.}\label{tab:reliable}
\begin{tabular*}{\linewidth}{@{\extracolsep{\fill}}llrrrrrr@{}}\toprule
Execution&Policy&Recall&Precision&Coverage&$F_1$&Abstain&Format\\\midrule
Strict&Frequency&15.25&79.20&19.26&25.58&80.73&0.01\\
&Direct&13.31&81.55&16.32&22.89&72.32&11.36\\
&ImagineQ&10.91&83.43&13.08&19.30&59.34&27.58\\
&ImagineTool&11.08&88.28&12.55&19.68&65.21&22.24\\
&Hybrid, original&15.26&79.20&19.26&25.59&80.72&0.01\\
&Hybrid, Qwen&15.33&79.28&19.34&25.69&80.65&0.01\\
&Hybrid, Codex&15.81&79.76&19.82&26.39&80.16&0.01\\\midrule
Fallback&Frequency&47.23&48.60&97.19&47.90&2.80&0.01\\
&Direct&32.75&52.95&61.85&40.47&26.79&11.36\\
&ImagineQ&25.92&54.73&47.37&35.18&25.05&27.58\\
&ImagineTool&27.35&54.28&50.38&36.37&27.38&22.24\\
&Hybrid, original&47.23&48.60&97.19&47.90&2.80&0.01\\
&Hybrid, Qwen&47.27&48.64&97.19&47.95&2.80&0.01\\
&Hybrid, Codex&47.60&48.97&97.20&48.27&2.78&0.01\\\bottomrule
\end{tabular*}\end{table}

\section{Hybrid acquisition and the value of an occupied position}\label{app:hybrid}
\subsection{Reconstructing the decision without access to the question}
For each observation, planner, instruction pair and budget we retain the ordered proposals from \textsc{ImagineTool}. We use the original 30 accepted implementations in all hybrid arms. The replay distinguishes proposal occurrences from decisions because several proposals can compete for one position. The Qwen and Codex arms additionally admit 106 and 1,412 reconstructions, respectively. We take the first qualifying program in the original ranking, irrespective of how many development questions it answered beyond the admission threshold. A program that subsequently abstains still occupies its position. No policy uses the evaluation question, its family, the reference answer or the program's evaluation behavior in making this choice. Since the proposals precede the new allocation, this replay estimates the value of reusing proposed programs. Generating proposals conditioned on the frequency ranking would test a different policy. We reconstruct the first resolving operation from recorded case-specific outputs and check that the required physical dependencies are present. No exact development lookup resolves an evaluation case. Programs receive the same public inputs as in the isolated evaluations of Appendix~\ref{app:impact}. We preserve the first answer even when it is wrong. We verified all 83,160 \textsc{Frequency} selections and strict outcomes. Across 221,734 valid catalog plans from \textsc{Frequency}, \textsc{Direct} and \textsc{ImagineQ}, the audit reproduces strict outcomes including 26 recorded answer-format failures. All hybrid variants match \textsc{Frequency} at $K=0$.

\subsection{What changes when a program occupies a position?}
Table~\ref{tab:slot} implements Equation~\eqref{eq:exchange}. With a binding budget, the empty-position control removes the lowest ranked selected tool. With spare capacity, leaving a position empty preserves every catalog choice. For random replacement we choose uniformly from the selected additions when one must be displaced. For random catalog acquisition we keep $F_{K-1}$ and sample uniformly from the remaining eligible catalog, including the original $K$th choice. We leave the position empty if the catalog is exhausted. For the rate-matched control we withhold one position independently of the scenario with probability equal to the observed admission frequency among decisions in the same environment, planner, instruction pair and budget. We integrate over each discrete distribution exactly.
\begin{table}[!ht]\centering\small
\caption{\textbf{Allocation controls for the Codex hybrid.} Changes in correct answers relative to \textsc{Frequency}. The two indented rows partition the first row. Intervals in the final column are bounds on net counts from uncertain fallback responses. Fractional entries are expectations.}\label{tab:slot}
\begin{tabular*}{\linewidth}{@{\extracolsep{\fill}}lrrr@{}}\toprule
Allocation rule & Strict & Frozen & Fallback bounds\\\midrule
First admitted tool &398&262&$[81,679]$\\
\quad Replaces a selected tool (940 decisions)&272&164&$[34,472]$\\
\quad Uses spare capacity (436 decisions)&126&98&$[47,207]$\\\midrule
Leave the same position empty&$-16$&$-13$&$[-250,462]$\\
Withhold one position at the matched rate&$-8.69$&$-9.53$&$[-251.41,482.42]$\\
Choose a random eligible catalog tool&$-9.53$&$-9.15$&$[-113.31,203.41]$\\
Displace a random selection for the same program&392&245.75&$[78.67,629.67]$\\
Preserve nearest retrieval and dedicated fallback&358&239&$[70,616]$\\
Install all admitted programs within budget&398&262&$[81,679]$\\
Reserve a position even if all proposed tools fail&386&233&$[-253,1269]$\\\bottomrule
\end{tabular*}\end{table}
When the exchange would remove nearest-transition retrieval or the dedicated fallback operation, the preservation control retains the frequency selection. Installing all admissions reduces the number of frequency choices by the number admitted. The last control leaves the reserved position vacant after unsuccessful construction whenever the planner proposes a program. Relative to the random eligible catalog control, the hybrid improves strict accuracy by 0.572 points (95\% interval 0.463 to 0.691). Relative to displacing a random selection for the same program, the gain is 0.008 points (0.001 to 0.018). We use 10,000 paired draws of source groups within environments with seed 20261226. Each draw retains the observed environment weights. We report the 2.5th and 97.5th percentiles.

\subsection{Bounds on fallback responses}
On every changed decision that reaches hosted inference in the primary hybrid, the same case, planner, instructions and budget have a recorded \textsc{Frequency} response. We reuse that response. For controls without a matching response, we assign abstention and include the decision in the uncertainty bounds. Of 598 uncertain hosted responses for Codex, 181 were correct under \textsc{Frequency}. The sample bounds are therefore $262-181=81$ and $262+(598-181)=679$. At the lower bound the paired 95\% interval is $[-0.007,0.237]$ points. This separates sampling variation from uncertainty about how a hosted model would respond to altered evidence. Under strict execution any such response contributes zero correct answers.

\subsection{Sources of variation across scenarios}
We define a lower-frequency question as one for which at least one task operation occurs on fewer than 20\% of development cases in its catalog. This diagnostic classifies 172 Plancraft, 74 ScienceWorld, 24 CLEVRER and 17 SimPhysQA questions. We use separate catalogs for the arm and the load. In Plancraft, inventory transfer and material conservation each occur on 94 of 876 development examples, and smelting occurs on 42. The least frequent operation required for grid questions occurs on 740. Only the post hoc analysis associates the revealed target with its frequency band.
\begin{table}[!ht]\centering\small
\caption{\textbf{Where the hybrid changes predictions.} Each block partitions the same 71,280 decisions with positive budgets. Changes use the Codex hybrid relative to the corresponding \textsc{Frequency} decisions. The last column bounds the change if every uncertain hosted response is incorrect or correct.}\label{tab:hetero}
\begin{tabular*}{\linewidth}{@{\extracolsep{\fill}}lrrrrr@{}}\toprule
Group&Strict net&Strict (pp)&Frozen net&Frozen (pp)&Fallback bounds\\\midrule
Plancraft&374&1.047&252&0.706&$[96,622]$\\
ScienceWorld&32&0.229&12&0.086&$[-13,59]$\\
CLEVRER&0&0&0&0&$[0,0]$\\
SimPhysQA&$-8$&$-0.111$&$-2$&$-0.028$&$[-2,-2]$\\\midrule
Lower frequency&362&1.752&241&1.166&$[227,315]$\\
Common&36&0.071&21&0.041&$[-146,364]$\\\midrule
GPT-4.1&74&0.311&51&0.215&$[16,112]$\\
GPT-4.1 mini&0&0&0&0&$[0,0]$\\
Llama 3.3 70B&324&1.364&211&0.888&$[65,567]$\\\midrule
No guidance&76&0.426&48&0.269&$[7,124]$\\
Acquisition only&123&0.690&86&0.483&$[38,220]$\\
Answering only&76&0.426&47&0.264&$[1,118]$\\
Both&123&0.690&81&0.455&$[35,217]$\\\bottomrule
\end{tabular*}\end{table}
Table~\ref{tab:hetero} shows that the overall frequency contrast is concentrated in Plancraft. For the exploratory within-environment comparison we resample its 324 source groups together across both families of questions, recomputing the two denominators in each of 10,000 draws with seed 20270101. The difference in gains between less frequent and common requirements is 1.899 points (1.458 to 2.382) with frozen fallback and 2.847 points (2.337 to 3.385) under strict execution. At $K\in\{1,2,3,4,6\}$ every Plancraft program displaces a catalog tool because six catalog additions remain eligible. The respective contrasts are 1.388 (1.002 to 1.819) and 2.274 (1.813 to 2.772). The intervals describe individual comparisons and do not adjust for multiple testing.

\paragraph{Guidance and construction.} Each guidance condition has 17,820 positive-budget decisions. We compare acquisition guidance with no acquisition guidance while averaging over both answering conditions. With fallback allowed, guidance changed accuracy by $-1.26$ points for \textsc{Direct}, $-0.83$ for \textsc{ImagineQ} and $+0.05$ for \textsc{ImagineTool}. For the latter the interval spans $-0.40$ to $+0.51$. On the original plans, acquisition guidance increased the gain from Codex reconstruction by 0.202 points (0.080 to 0.329). Under hybrid allocation, strict gains rose from 76 to 123 decisions in each answering condition. The treatment changes which computations the agent proposes, so these differences include changes in the available programs.

\paragraph{Replication across settings.} Of 288 positive-budget model, environment, instruction and budget combinations, the Codex hybrid improved strict accuracy in 66, tied in 216 and trailed in six. With frozen fallback the counts were 52, 232 and four. GPT-4.1 mini proposed no programs, and no CLEVRER proposal qualified. The hybrid thus coincides with \textsc{Frequency} by design in these settings. Across all 83,160 decisions including $K=0$, the Codex hybrid increases strict accuracy from 14.34\% to 14.82\% and frozen accuracy from 44.70\% to 45.02\%. The 266 improvements with frozen fallback span 84 distinct questions in 81 source groups. The 406 strict improvements span 116 questions in 110 groups.
\end{document}